\documentclass[twocolumn, switch]{article}

\usepackage{preprint}
\usepackage[utf8]{inputenc}
\usepackage[T1]{fontenc}

\usepackage{graphicx}
\usepackage{subcaption}
\usepackage{amsmath, amssymb}
\usepackage{xcolor}
\usepackage{xspace}
\usepackage{lineno}
\usepackage[numbers,square]{natbib}

\usepackage{tabularx}
\usepackage{booktabs}
\usepackage{multirow}
\usepackage{float}

\makeatletter
\DeclareRobustCommand\onedot{\futurelet\@let@token\@onedot}
\def\@onedot{\ifx\@let@token.\else.\null\fi\xspace}

\def\ie{\emph{i.e}\onedot}

\def\wrt{w.r.t\onedot} 
 
\def\etal{\emph{et al}\onedot}
\makeatother

\usepackage{hyperref}
\hypersetup{
    colorlinks=true,
    linkcolor=purple,
    urlcolor=blue,
    citecolor=cyan,
    anchorcolor=black
}

\usepackage{authblk}

\title{More transparency on transparent image classification models}

\author[1]{Robin Pujol}
\author[1]{Celestin Meyer}
\author[1]{Ronan Sicre}
\affil[1]{University of Toulouse, CNRS, IRIT, Toulouse, France}

\begin{document}

\twocolumn[\begin{@twocolumnfalse}
    \maketitle
    \begin{abstract}

This paper focuses on concept-based explainable-by-design models for image classification, also referred to as transparent models. 
More specifically, we study \emph{part-} or \emph{prototype-} based models. 
These models base their decisions on a short latent vector that aggregates the scores of latent concepts, named \emph{parts}.
These parts are activated by spatial regions in images and can be interpreted to better understand the model's decisions.
Since existing models are not easily comparable, our goal is to provide more transparency on the impact of architecture design and constraint choices.
Specifically, we propose a unifying framework with interchangeable backbones, part extractions and numerous regularizations.
These configurations are evaluated in terms of accuracy, but we also propose several visualizations and metrics inspired by the eXplainable AI (XAI) field to quantify the explainability capabilities of the learned \emph{parts}.
Finally, our framework allows novel part extractions and constraints. In particular, we propose a region-based part learning method and binary or ternary part activations to simplify the understanding of model decisions.

\end{abstract}
    \vspace{0.5cm}
\end{@twocolumnfalse}]

\section{Introduction}

The field of computer vision and deep learning  has received massive attention from academia and industry. The research community is growing tremendously. Various image recognition problems are getting solved by very large general models. However, the ever increasing models call for explainability methods so that trustworthy models can be deployed in high-risk scenarios. 

The early works on interpretability gave birth to the field of eXplainable AI.
XAI regroups a mass of works with very diverse viewpoints and expectations.
As a young field, we can observe a lack of common ground and good practice in evaluations.
While the community improves on this aspect, the amount and frequency of papers makes the literature hard to navigate.

\begin{figure}[th]
    \centering
    \includegraphics[width=0.48\textwidth]{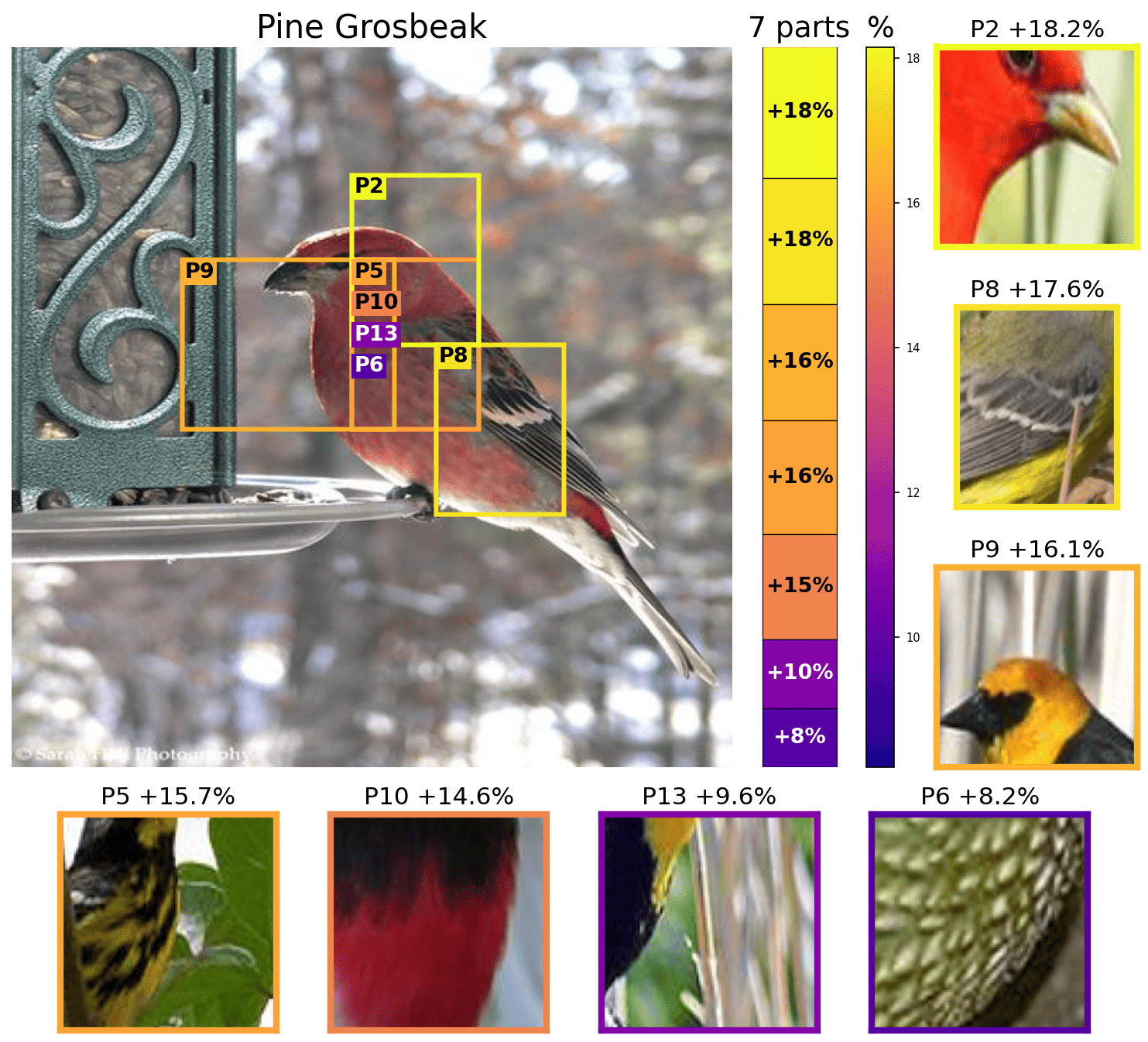}
    \caption{Decision of our binary regional part model. This model activated 7 out of the 20 parts to take its decision. Parts are visualized by their prototypes.}
    \label{fig:bin}
\end{figure}

In this work, we aim to provide a clear view on the benefits of a specific set of transparent models: part-based models. 
Taking inspiration from works of the last decade \cite{felzenszwalb2009object,juneja2013blocks,doersch13,Sicre15A}, several deep architectures are proposed modeling parts or prototypes, following the popular Prototypical Part Network (ProtoPNet) \cite{DBLP:journals/corr/abs-1806-10574,DBLP:journals/corr/abs-2011-14340,DBLP:journals/corr/abs-2112-02902,9709918,Nauta_2023_CVPR,Sicre_2023}.
These models compress the information into a part activation vector used as the final image representation, before a linear classifier.
Having a prediction linearly based on a set of interpretable parts renders the model somewhat transparent and therefore easier to trust and explain, see \autoref{fig:bin}.

It is interesting to note that these methods differ from existing post-hoc concept extraction methods, such as CRAFT \cite{fel2023craft}, as the constraints are directly imposed during training.
Moreover, part models also differ from Concept-Bottleneck Models (CBM) \cite{koh2020concept}, as these require annotated concept, whereas parts are latent vector optimized to perform a classification task.
The work of Poeta \etal \cite{poeta2023concept} provides a clear categorization of recent concept-based methods. 

In this work, we make the following contributions:

\begin{itemize}
    \item A new and simple unifying framework compatible with multiple backbones, architectures, regularizations, and constraints is proposed.
    Moreover, all these design choices can be easily plugged in and out.
\item Our model includes several improvements, such as the compatibility with transformer backbones, a finetunable backbone for regional parts, a hybrid regularization with shared and non-shared parts \wrt categories.
\item Activation quantization of parts is introduced to simplify model explanations. A part can be observed or not with a binary activation. Also, a part can have a positive, negative, or null contribution with a ternary activation.
\item We propose visualizations of parts for decisions and categories. Moreover, we create novel explainability metrics to better study part constraints.

\end{itemize}

\section{Related Work}


Early explainability methods are categorized as transparency or post-hoc interpretability \cite{lipton2016mythos}. Transparency methods make a model, or part of it, transparent.
On the other hand, post-hoc methods treat the model as a black box and would provide explanations a posteriori, often focusing on attribution methods.
Zhang \etal then provide a finer categorization \cite{zhang2021survey}, while keeping  active and passive as the two main categories.
Passive and active refer to post-hoc and transparency methods, respectively.
Later, a large variety of concept-based methods appeared and the work of Poeta \etal \cite{poeta2023concept} presents a fine categorization of such methods.
Following this classification, our work focuses on building \emph{transparent}, or \emph{explainable-by-design} models. More specifically, our methods fall into the unsupervised, concept-basis or prototype-based category \cite{poeta2023concept}.

Before discussing prototype-based methods, we will  review previous works on part-based models, dating  from the previous decade, which largely influenced these methods.

\subsection{Part-based approaches}

Most approaches define parts as discriminative image regions that help differentiate between categories.
Methods differ in how candidate regions are selected and how discriminability is assessed.
Ullman \etal \cite{Ullman2001gh} sample random region candidates and detect parts via template matching; a part is a template more likely to appear in one class than in others.
The constellation model \cite{weber10} represents classes by both part appearance and relative spatial configuration, modeled with a per-class probability density function.
The deformable part model \cite{felzenszwalb2009object} selects discriminative regions overlapping a bounding box and uses latent variables to align regions to the root part.

Later approaches inspired by \cite{Ullman2001gh} decouple the problem into two stages: part learning, then training a classifier based on parts responses.
Juneja \etal \cite{juneja2013blocks} identify candidate regions via low-level segmentation, learn part classifiers on these regions, and iterate until an Entropy-Rank criterion is satisfied.
Doersch \etal \cite{doersch13} discover discriminative regions with a density-based mean-shift algorithm that finds patch clusters maximizing inter-class discrimination.
Sicre \etal \cite{Sicre15A,sicre17b} use a \emph{softassign}-like matching algorithm to iteratively refine parts and assign regions to parts.
Mettes \etal \cite{Mettes15} learn parts shared across categories via boosting.
Parizi \etal \cite{parizi2014automatic} jointly optimize part representations and category classifiers in a single iterative procedure using the concave-convex method, explicitly targeting the final classification objective.
A few other works tackle fully unsupervised part discovery \cite{doersch2012makes,singh12,sicre17,zhang2019unsupervised}.


While these works started with visual descriptors based on oriented gradients, later methods use embeddings derived from pretrained Convolutional Neural Networks (CNNs).
Naturally, the following works focus on part-based architectures.

\begin{figure*}[ht]
    \centering
    \includegraphics[width=\textwidth]{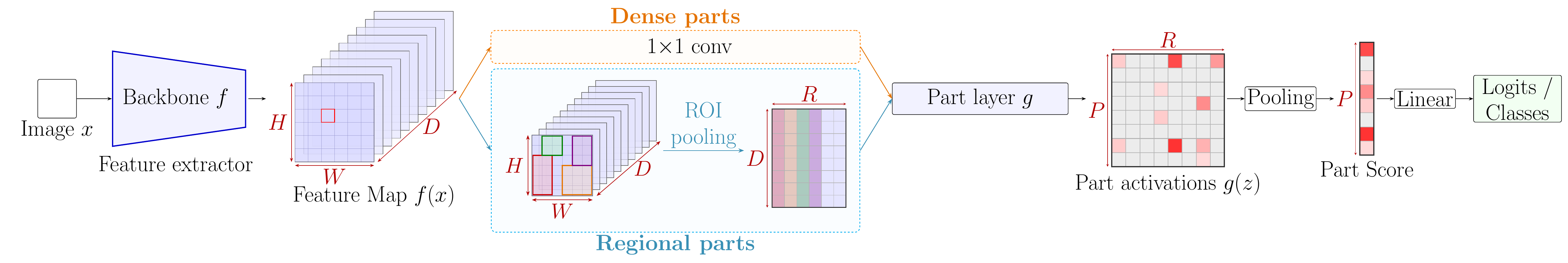}
    \caption{Proposed part-based architecture: an input image is given to a backbone function to extract localized feature maps. Then for dense parts, a simple $1*1$ convolutional layer is applied to reduce dimensionality. If we learn regional parts instead, a region-of-interest pooling is applied to obtain a fixed set of random regions described by average pooling the features. Both versions of the model go through the part layer. Then, max-pooling is applied per part and a final linear layer performs the classification. }
    \label{fig:architecture}
\end{figure*}

\subsection{Part-inspired architectures}

The success of detection architectures such as Region-CNN \cite{rcnn}, Fast R-CNN \cite{Girs15}, Faster R-CNN \cite{ren15} shows that region-based features can be a building block for recognition.
Spatial Transformer Networks \cite{jaderberg15} introduced learnable geometric transformations that are later applied to deformable part modeling \cite{dai2017deformable}.

Chen \etal \cite{chen2019scene} first build prototype-agnostic scene layouts where part-like features and their spatial relations are encoded via graph convolutions to recognize scenes.
%
The influential Prototypical Part Network (ProtoPNet) \cite{DBLP:journals/corr/abs-1806-10574} learns prototypical part representations and provides interpretability by design.
To classify an image, the model computes the similarity between the latent representation of a prototype and an image patch. 
The resulting similarities are pooled over the entire image and given to a linear layer for the classification.
The interpretability of ProtoPNet comes from showing the reasoning process by visualizing important prototypes for the decision. 

TesNet~\cite{9709918} proposes a different similarity measure to learn prototypes, based on a Grassmann manifold, according to basic Riemannian geometry. The goal is to create a subspace for each class containing its class-specific prototypes. 
Another idea is to make prototypes shared across categories and the number of prototypes dynamic as in ProtoPShare~\cite{DBLP:journals/corr/abs-2011-14340}. The method introduces a pruning method in ProtoPNet by merging prototypes that have similar representations for the model. The main impact is to reduce the explanation size due to the number of prototypes. ProtoPool~\cite{DBLP:journals/corr/abs-2112-02902} also uses shared prototypes, but without a pruning step as ProtoPShare. 
The number of prototypes is fixed and defined before training, but they are not class-specific. 

Unlike the previous models, PIP-Net~\cite{Nauta_2023_CVPR} does not have a fixed number of prototypes. The method only needs an upper bound on the number of prototypes and selects as few prototypes as possible for good classification accuracy. The model also introduces a self-supervised pre-training and the capability to handle out-of-distribution data or detect multiple classes in an image.

Alternatively, DP-Net~\cite{Sicre_2023} learns parts focusing on a set of random regions extracted from the input image, following early part-based models \cite{Sicre15A}.
The main advantage is that parts can activate on regions of any size and not on a fixed-size grid as in the previous mentioned methods.
This comes at a computational cost, which is neglected by a simple and efficient model.
However, the backbone cannot be finetuned in this model, which is an important drawback.

All the part-based models introduced in this section present most of the model components and constraints that are tested in our model. These methods are also limited to convolutional models and are not compatible with transformers.
More recently, however, the ProtoViT \cite{protovit} proposes a part-based model compatible with transformers building on ProtoPNet \cite{DBLP:journals/corr/abs-1806-10574}.

\section{Methods}

We first propose a unified model that allows two part-based architectures, with dense or regional parts in Section \ref{subsec:architecture}. Our model includes multiple interchangeable regularizations, see Section \ref{subsec:regularizations}. 
We further introduce binary and ternary part activations to improve the model's interpretability, in Section \ref{subsec:binarization}.
Finally, we present our XAI metrics and visualizations in Section \ref{subsec:XAImetrics} and \ref{subsec:XAIvizu}.

\subsection{Architecture}
\label{subsec:architecture}

The full model is described in~\autoref{fig:architecture}.
First, we extract features from the full image with a CNN or a Transformer-based pre-trained backbone.
Then we have two options: \textit{Dense} parts, following the works of 
ProtoPNet \cite{DBLP:journals/corr/abs-1806-10574}, ProtoPShare \cite{DBLP:journals/corr/abs-2011-14340}, ProtoPool \cite{DBLP:journals/corr/abs-2112-02902}, TesNet \cite{9709918}, and PIP-Net \cite{Nauta_2023_CVPR}, or \textit{Regional} parts inspired by DP-Net \cite{Sicre_2023}.

The \textit{dense} part model reduces the number of channels through a $1 \times 1$ convolution, before going through the part layer.
The \textit{regional} part model extracts numerous random rectangular regions and average pools the representations of each region before the part layer. We note that input images have a larger size for regional parts allowing various region sizes and shapes.
Furthermore, we improve DP-Net \cite{Sicre_2023} by using differentiable region-of-interest (ROI) pooling.
This allows the finetuning of the backbone leading to improved performance, compared to DP-Net \cite{Sicre_2023}.
The dense and regional strategies are complementary. The regional parts can capture more variance in size, shape, and appearance than dense parts. However, dense parts are much lighter in terms of computation.

The part layer is a simple matrix multiplication that computes part activation for each position of the feature map in the dense model or for each region for the regional version. We obtain a matrix $g(z)$ of size $P \times R$, where $R=H \times W$ for dense and $R$ is the fixed number of regions for regional parts. 

Next, we apply a pooling method along the $R$ dimension. We use the common max-pooling, but several alternatives are studied in the supplementary material.
The pooling provides one score for each part of the model, as a $P$-dimensional vector.
This vector can be transformed into a binary or ternary vector, as we explain in the Section~\ref{subsec:binarization}, and is given to a final linear layer for the classification.

We finally note that our model is compatible with a set of transformer-based backbones that provide localized features, such as SwinT \cite{liu2021swintransformerhierarchicalvision}
and Mamba \cite{hatamizadeh2025mambavisionhybridmambatransformervision}.

\subsection{Regularizations}
\label{subsec:regularizations}

We now present all the regularizations compatible with our model. Each regularization can be applied to the model by adding it to the total loss ($\mathcal{L}_{\mathrm{total}}$). We assume that $W_{X}$ represents the weight matrix of a given   layer $X$. $M$ denotes a binary mask to make parts class specific. 
$f(x_i)$ represents the backbone output feature map of the $i\text{-}th$ image. 
$g(z,p_j)$ is the similarity between the extracted region embedding $z$ and the $j\text{-}th$ part. 
$P$ is the total number of parts, and $\mathcal{Z}=patches(f(x_i))$ represents the set of all region embeddings or locations in the feature map for regional or dense parts, respectively.  
Finally, $B$ is the batch size.

\paragraph{Class Specific (CS) \cite{DBLP:journals/corr/abs-1806-10574,9709918,Sicre_2023}:}  
constrains each fixed set of parts to contribute to the decision of a single class. A Mean Absolute Error (MAE) is computed on all the weights linking a part to the classes it is not assigned to.

{\small
\begin{equation}
    \mathcal{L}_{\mathrm{cs}}(W_{\mathrm{fc}}, M) = 
        \| W_{\mathrm{fc}} \odot M \|_1 
    \label{eq:loss_cs}
\end{equation}
}

Here $W_{\mathrm{fc}}$ denotes the weight of the classification layer and $M$ is a matrix of same dimensions masking the weights of the parts linked to their category.

We additionally propose a Class Specific hybrid (CSh) version, where the regularization is only applied to half of the parts. Thus, the model  learns both class specific and shared parts.
We note that an extra regularization can be applied on the Class Specific part to enforce a positive contribution to categories, see supplementary material.



\paragraph{Cluster \& Separation (CLSEP) \cite{DBLP:journals/corr/abs-1806-10574,DBLP:journals/corr/abs-2011-14340,DBLP:journals/corr/abs-2112-02902,9709918}:}  pulls parts of a class closer together ($\mathcal{L}_{{clst}}$), while pushing away parts of other classes ($\mathcal{L}_{{sep}}$).
Specifically, the loss brings the embeddings of the most important regions close to the parts of their specific class, while region embeddings are pushed away from the other parts.

{\small
\begin{equation}
	\mathcal{L}_{\mathrm{clst}} = -\frac{1}{B} \sum_{i=1}^{B} \max_{j : p_j \in P_{y_i}} \max_{z \in \text{patches}(f(x_i))} g(z, p_j)
    \label{eq:loss_clst}
\end{equation}

\begin{equation}
	\mathcal{L}_{\mathrm{sep}} = \frac{1}{B} \sum_{i=1}^{B} \max_{j : p_j \notin P_{y_i}} \max_{z \in \text{patches}(f(x_i))} g(z, p_j)
    \label{eq:loss_sep}
\end{equation}
}

\paragraph{Subspaces Separation (SUBSPACE) \cite{9709918}:}  distributes classes into distinct linear subspaces and maximizes  geometric distance between them.
Specifically, we want to represent each subspace with a corresponding orthogonal basis vector.
According to the basic Riemannian geometry of the Grassmann manifold, there is a subspace distance called Projection Metric.
This metric allows us to quantify geometric distance between each subspace.
The regularization is thus applied on the weights of the part layer as follows:

{\small
\begin{equation}
    \mathcal{L}_{\mathrm{sub}}(W_{parts}) = -\frac{1}{\sqrt{2}} \sum_{1 \le c_1 < c_2 \le C} \| W_{c_1}^\top W_{c_1} - W_{c_2}^\top W_{c_2} \|_F
    \label{eq:loss_sub}
\end{equation}
}

where $W_{c_1}$ and $W_{c_2}$ are the weights of the part layer related to the category $1$ and $2$.
$C$ is the number of classes and $||.||_F$ is the Frobenius norm.


\paragraph{Orthogonality (ORTHO) \cite{DBLP:journals/corr/abs-2112-02902,9709918,Sicre_2023}:}  encourages parts to be orthogonal, or distinct, from one another. Parts vectors ($\mathbf{w}{i}$) are regularized to have a unit $l2$-norm for the ORTHO and the following ASSIGN regularizations.

{\small
\begin{equation}
	\mathcal{L}_{\mathrm{ortho}}(W_{parts}) = \frac{2}{P(P-1)} \sum_{1 \le j < i \le P} (\mathbf{w}_i \cdot \mathbf{w}_j^\top)^2
    \label{eq:loss_ortho}
\end{equation}
}

\paragraph{Region Assignment (ASSIGN) \cite{Sicre_2023}:}  enforces a region or patch to be assigned to a single part.
The part scores are normalized with softmax and an entropy regularization is computed.

{\small
\begin{equation}
    p(z, p_j) = \frac{\exp(g(z, p_j))}{\sum_{l=1}^{P} \exp(g(z, p_l))}
    \label{eq:assign_1}
\end{equation}

\begin{equation}
    \mathcal{L}_{\mathrm{assign}} = -\frac{1}{B \cdot |\mathcal{Z}|} \sum_{i=1}^{B} \sum_{z \in \mathcal{Z}} \sum_{j=1}^{P} p(z, p_j) \log\bigl(p(z, p_j)\bigr)
    \label{eq:assign}
\end{equation}
}

All these regularizations are simply added to the total loss and are weighted with a constant $\lambda$ to adjust their importance.

{\small
\begin{equation}
\begin{split}
    \mathcal{L}_{\mathrm{total}} = & \ \mathcal{L}_{\mathrm{cce}} + \lambda_{\mathrm{cs}}\mathcal{L}_{\mathrm{cs}} + \lambda_{\mathrm{clst}}\mathcal{L}_{\mathrm{clst}} + \lambda_{\mathrm{sep}}\mathcal{L}_{\mathrm{sep}} \\
    & + \lambda_{\mathrm{sub}}\mathcal{L}_{\mathrm{sub}} + \lambda_{\mathrm{ortho}}\mathcal{L}_{\mathrm{ortho}} + \lambda_{\mathrm{assign}}\mathcal{L}_{\mathrm{assign}}
\end{split}
\label{eq:total_loss}
\end{equation}
}

Here $\mathcal{L}_{\mathrm{cce}}$ is the main loss computing the categorical cross entropy between the prediction of the model and the ground truth labels.

\subsection{Binary and ternary quantization}
\label{subsec:binarization}

While several previous works \cite{Nauta_2023_CVPR,DBLP:journals/corr/abs-2011-14340} proposed pruning method to reduce the number of parts to facilitate explanation, we propose to go further in this direction.
Our contribution is to be able to replace the score vector representing the parts activation by a binary or ternary vector. 
The binary vector $\{0,1\}$ represents the presence or absence of a part in the input.
Then, the ternary vector $\{-1,0,1\}$ allows each part to have a positive, negative or null contribution to the decision.
To compute these vectors, we use a  Straight-Through Estimator (STE) \cite{ste}, where we learn one or several thresholds for each part. 
We also use a temperature-scaled sigmoid relaxation \cite{hubara2016binarized} to facilitate the model training. The learned temperature parameter controls the sharpness of the approximation.

Let $x \in \mathbb{R}$ denote an activation, $T > 0$ a learnable temperature parameter, and $\sigma(z) = (1 + e^{-z})^{-1}$ the standard logistic sigmoid. For any discrete mapping $y = f_{\text{hard}}(x, \theta)$ admitting a continuous equivalent function $\tilde{y} = f_{\text{soft}}(x, \theta)$, the forward evaluation uses the discrete mapping, while the backward pass replaces the discontinuous derivative with the continuous equivalent function.
Computationally, this is realized via the stop-gradient operator:
{\small
\begin{equation}
    y_{\text{STE}} = \tilde{y} + \operatorname{sg}\left(y - \tilde{y}\right)
    \label{eq:ste}
\end{equation}
}
where $\operatorname{sg}(\cdot)$ stops backward gradient propagation.

\paragraph{Binary } For a single learnable threshold $\theta \in \mathbb{R}$ and target values $(v_{\text{off}}, v_{\text{on}})$:
{\small
\begin{align}
    \tilde{y}_{\text{bin}} &= v_{\text{off}} + (v_{\text{on}} - v_{\text{off}}) \cdot \sigma\left(\frac{x - \theta}{T}\right) \\
    y_{\text{bin}} &= v_{\text{off}} + (v_{\text{on}} - v_{\text{off}}) \cdot \mathbb{I}(x > \theta)
\end{align}
}

\paragraph{Ternary} Ternary activation defines three operational states (e.g., negative, null, positive) bounded by two ordered thresholds $\theta_{\text{low}} < \theta_{\text{high}}$. To enforce strict ordering during gradient updates, we parameterize:
{\small
\begin{equation}
    \theta_{\text{high}} = \theta_{\text{low}} + \operatorname{softplus}(\delta), \quad \delta \in \mathbb{R}
    \label{eq:softplus}
\end{equation}
}
Given target levels $(v_{-}, v_{0}, v_{+})$, we compute the positive and negative probabilities:
{\small
\begin{align}
    p_{+} = \sigma\left(\frac{x - \theta_{\text{high}}}{T}\right), \quad 
    p_{-} = \sigma\left(\frac{\theta_{\text{low}} - x}{T}\right)
\end{align}
}

\begin{equation}
    p_{0} = \max(0, 1 - p_{+} - p_{-})    
    \label{eq:p_0}
\end{equation}
The continuous relaxation and its discrete counterpart are then given by:
{\small
\begin{align}
    \tilde{y}_{\text{ter}} &= v_{+} p_{+} + v_{-} p_{-} + v_{0} p_{0} \label{eq:y_tilde_ter} \\
    y_{\text{ter}} &= v_{+} \mathbb{I}(x > \theta_{\text{high}}) + v_{-} \mathbb{I}(x < \theta_{\text{low}}) \nonumber \\
    &\quad + v_{0} \mathbb{I}(\theta_{\text{low}} \le x \le \theta_{\text{high}}) \label{eq:y_ter}
\end{align}
}

We can see $p_x$ as the activation of the value in $v_x$. 

Additionally, we propose to further constrain our model by adding a simple $l1$ regularization on the activation vector $y_{\text{STE}}$. Thus, we encourage sparsity in $y_{\text{STE}}$.

Finally, we can combine our binary activation with other regularizations applied on the part layer weights mentioned above and particularly the class specific (CS) and its hybrid version (CSh).


\subsection{Explainability metrics} 
\label{subsec:XAImetrics}

Previous works mainly focus on classification performance; we therefore propose specific metrics inspired by eXplainable AI. These metrics focus on the impact of parts in the recognition.
We thus propose part Insertion/Deletion, inspired by the Concept-Insertion/Concept-Deletion~\cite{fel2023holisticapproachunifyingautomatic} and Insertion/Deletion~\cite{petsiuk2018rise}. 

For a given image and a category, these metrics iteratively insert or delete parts, starting from the most important regarding the impact on the decision. 
Deleted and not inserted parts have a score set to zero.
Then, the predictions are computed at each iteration and averaged.
The insertion/deletion is operated either at the part layer level, to compute Parts Deletion (PD) and Parts Insertion (PI), or at the feature maps level, to compute PDf and PIf respectively.
Specifically, we have $Y^c = \sigma(\text{Net}(x))_c$, $\bar{O}^c = \sigma(\overline{{\text{Net}}}(x))_c$ and $\tilde{O}^c = \sigma(\widetilde{{\text{Net}}}(x))_c$, with $\sigma$  as the softmax operator. Then, $\overline{{\text{Net}}}$ and $\widetilde{\text{Net}}$ are the Net with the deleted/inserted parts in the part layer, or in the feature maps.

Parts Deletion (PD) (top-k parts deleted):
\begin{equation}
    \text{PD} = \frac{1}{N} \sum_{i=1}^N \min\left( 1,\frac{\bar{O}_i^c}{Y_i^c}\right)  \times 100
    \label{eq:part_d}
\end{equation}

Parts Insertion (PI) (only top-k parts remain):
\begin{equation}
    \text{PI} = \frac{1}{N} \sum_{i=1}^N \min\left(1,\frac{\tilde{O}_i^c}{Y_i^c}\right)  \times 100
    \label{eq:part_i}
\end{equation}

Where $N$ is the size of a defined set of threshold values between 1 and 40 (1, 5, 10, 15, 20, 25, 30, 35, 40).
Indeed, we focus on the parts that contribute the most to the prediction and leave the rest that do not have much impact on the class.
However, for the feature map versions PDf and PIf, we remove feature map locations one at a time ranked in terms of contribution to the decision and average all predictions. Then $N$ becomes the total number of locations in the feature map.
Finally, we note that the contribution of every part is computed as its score multiplied by the weight of the classification layer.






\subsection{Explainability visualizations} 
\label{subsec:XAIvizu}

We also study various types of visualizations.
These visualizations can be obtained for a decision of a given input, as for standard image classifier.
However, these explanations directly highlight the contribution of parts through the visualization of regions maximizing their score.
Moreover, category level explanations can be obtained by visualizing the parts that have more influence on a given class, or that discriminate two given classes. 

\paragraph{Saliency maps}

We first provide visualizations showing the most important areas of an image for a given predicted class $c$ with a saliency map $S$. 
Inspired by Class Activation Maps (CAM) \cite{cam}, we create an adapted version for part models.
In our model a single linear layer is applied on the part scores, which are max-pooled over all regions or locations coming from the feature maps.
We thus compute a weighting score for every region of the image or feature map location, by multiplying the score of maximal regions by the weight of the linear layer.




\begin{equation}
S_z^c = \sum_{i=1}^{P} 
\begin{cases}
\ g(z,p_i) \times W_{i,c} \ \ \  \text{if $g(z,p_i)$ maximum over  $\mathcal{Z}$}\\
\ 0 \ \ \ \ \ \ \ \ \ \ \ \ \ \ \ \ \ \ \ \ \ \ \ \ \    \text{otherwise}
\end{cases}
\end{equation}

Where $S_z^c$ is the saliency at location $z$ for class $c$. Inspired by GradCAM \cite{gradcam} and saliency \cite{saliency}, we propose a second saliency map definition based on gradient.

\begin{equation}
S_z^c = \sum_{i=1}^{P} 
\begin{cases}
\ \frac{\partial y^c}{\partial g(z,p_i)} \ \ \  \text{if $g(z,p_i)$ maximum over  $\mathcal{Z}$}\\
\ 0 \ \ \ \ \ \ \  \ \ \ \ \ \ \    \text{otherwise}
\end{cases}
\end{equation}

Where $y^c$ is the prediction of class $c$.
We note that these two saliency maps are passed through a ReLU, upsampled, and normalized to allow for visualizations.


\paragraph{Binary/ternary explanations}

Our proposed binary and ternary parts come with visualizations.
Regarding binary parts, we can simply visualize activated parts and propose a coloring scheme to show their participation in the prediction.
The parts activated can be further visualized by showing the corresponding prototype, \ie the region from the train set that most strongly activates the part.
For ternary parts, we similarly visualize parts  with positive or negative contributions.

\paragraph{Class-level explanations}

Interestingly, part models can offer category-level information about influential parts.
Indeed, using the weight of the linear layer, we know the most important parts for a given category.
Parts can be further visualized through prototypes.
Moreover, we can also find the parts that are the most discriminative between two specific categories, from the same weight matrix.

\section{Experiments}

\subsection{Data}

We follow the previous works and focus on two datasets for fine-grained classification: bird species with CUB-200-2011~\cite{WahCUB_200_2011} and Stanford Cars~\cite{6755945} for car categories (brand, model, year).
Specifically, we use 90\% of the official train set for training and 10\% for validation.
We note that following earlier works, images are cropped with labeled bounding boxes for baselines and dense parts, while we keep the original size for regional parts. More results on the effect of cropping are provided in supplementary material.

\subsection{Backbone models}

Most previous works solely use CNNs in their evaluation with a focus on the ResNet-50 \cite{he16} pretrained on ImageNet~\cite{5206848}. However, we evaluate numerous other backbones, such as iResNet-50  pretrained on iNaturalist~\cite{vanhorn2018inaturalistspeciesclassificationdetection}, DenseNet-161 \cite{huang2018denselyconnectedconvolutionalnetworks}, SwinTransformer \cite{liu2021swintransformerhierarchicalvision}
and MambaVision \cite{hatamizadeh2025mambavisionhybridmambatransformervision}.
We note that the transformer models used all provide region-based features, which is needed for our models.


\subsection{Implementation details} 

First, the input image resolutions are $224 \times 224$ for dense parts \cite{DBLP:journals/corr/abs-1806-10574} and $544 \times 544$ for the regional parts \cite{Sicre_2023}.
For regional parts, 500 random regions are extracted per image.
Unless stated otherwise, part models use 20 parts per class (4,000 parts for CUB and 3,920 for CARS).
To mitigate the increased computation of part models, we train  the dense model for 40 epochs, the regional one for 20 epochs, and the baseline finetuning for 150 epochs.
Each epoch covers the augmented training set.
Such training takes around 12-30 hours for the regional part, 3-6 hours for the dense part, and 7-10 hours for baselines, on a single V100 GPU.

For regularizations, lambdas are selected based on performance on the validation set. We set them to 
$\lambda_{\text{cs}} = 10^5, \lambda_{\text{csh-dense}} = 10^6, \lambda_{\text{csh-region}} = 10^4
, \lambda_{\text{clst}} = 0.8, \lambda_{\text{sep}} = 0.8 , \lambda_{\text{sub}} = 10^{-7} ,  \lambda_{\text{ortho}} = 100, \ \text{and} \  \lambda_{\text{assign}} = 10.$


\subsection{Quantitative Results}



\paragraph{Baselines} 
We first aggregate the results presented in previous works on CUB, see \autoref{tab:baselines}. Since some of the methods are difficult to reproduce and compare, the reported results do not always match across papers.
These results give us an overview of the performance and provide some insight into model ranking.

\paragraph{Backbones} 
We now evaluate the performance of dense and regional part models compared to standard finetuning of the same backbone for the CUB-200 and Stanford cars datasets, see \autoref{tab:backbones}.
We observe that overall, iResNet-50 and  SwinT provide the best performance among CNNs and transformers, respectively. We observe that regional parts offer the best performance in all but one case.
In the following, we focus on the common ResNet-50.




\begin{table}[t]
    \centering
    \footnotesize
    \setlength{\tabcolsep}{3.5pt}
    \begin{tabularx}{\columnwidth}{@{} X *{3}{>{\centering\arraybackslash}p{1.8cm}} @{}}
        \toprule
        \textbf{Backbone} & \textbf{Model}& \textbf{Source}& \textbf{Accuracy (\%)} \\
        \midrule
         ResNet-50 & ProtoPNet & \cite{Nauta_2023_CVPR}   & 79.2 \\
                  &  ProtoPShare  & \cite{Nauta_2023_CVPR}      & 74.9 \\
                 &  ProtoPool   & \cite{Nauta_2023_CVPR}     & 85.5 \\
                  &  PIP-Net    & \cite{Nauta_2023_CVPR}   & 84.3 \\
                  &  DP-Net  & \cite{Sicre_2023}     & 84.9 \\
                \midrule
        iResNet-50 & ProtoPool & \cite{DBLP:journals/corr/abs-2112-02902} & 85.5 \\
        \midrule
        DenseNet-161   & ProtoPNet & \cite{DBLP:journals/corr/abs-2011-14340} &  70.8\\
                &  ProtoPShare  & \cite{DBLP:journals/corr/abs-2011-14340}   & 76.5 \\
& ProtoPNet & \cite{9709918} &  80.8\\
        &  TesNet   &  \cite{9709918}   & 84.6 \\
        
& ProtoPNet & \cite{protovit} &  80.1\\
        & ProtoPool & \cite{protovit} &  80.3\\
                & TesNet & \cite{protovit} &  81.5\\

                \midrule
        DeiT-Tiny & ProtoViT & \cite{protovit} & 82.9 \\
                DeiT-Small & ProtoViT & \cite{protovit} & 85.4 \\

        \bottomrule
    \end{tabularx}
    \caption{Performance of various baselines and backbones on CUB.}
    \label{tab:baselines}
\end{table}

\begin{table}[t]
    \centering
    \footnotesize
    \setlength{\tabcolsep}{6pt}
    \begin{tabularx}{\columnwidth}{@{} X *{3}{>{\centering\arraybackslash}p{1.8cm}} @{}}
        \toprule
        \textbf{Model} & \textbf{Baseline} & \textbf{Dense parts} & \textbf{Regional parts} \\
        \midrule
        \multicolumn{4}{c}{\textbf{CUB}} \\
        
        \midrule
        ResNet-50    & 82.0 & 83.3 & \textbf{85.9} \\
        iResNet-50   & 86.0 & 86.1 & \textbf{87.7} \\
        DenseNet-161 & 85.5 & 84.2 & \textbf{87.1} \\
        \midrule
        SwinT       & 85.5 & 89.3 & \textbf{89.6} \\
        MambaVision  & 86.4 & \textbf{86.7} & 85.6 \\
                \midrule
        \multicolumn{4}{c}{\textbf{CARS}}    \\
                \midrule
        ResNet-50    & 90.7 & 90.9 & \textbf{92.6} \\
                \midrule
        SwinT       & 92.3 & 92.8 & \textbf{93.5} \\
        \bottomrule
    \end{tabularx}
    \caption{Performance obtained for standard finetuning, dense parts and regional parts with different convolutional and transformer backbones, on the CUB and CARS dataset.}
    \label{tab:backbones}
\end{table}

\paragraph{Regularizations}

We now study the performance of the various regularizations presented in Section \ref{subsec:regularizations}. The results obtained in \autoref{tab:accuracy_regularizations} do not show a large impact on accuracy in general.
However, we observe that the Class Specific improves the performance on dense parts and that Region Assignment helps regional parts. Finally, we see that our hybrid CS improves the results over CS for regional parts.


\begin{table}[t]
    \centering
    \footnotesize
    \setlength{\tabcolsep}{6pt}
    \begin{tabularx}{\columnwidth}{@{} X *{2}{>{\centering\arraybackslash}p{1.8cm}} @{}}
        \toprule
        \textbf{Variants} & \textbf{Dense parts} & \textbf{Regional parts} \\
        \midrule
        Base & 83.3 & 85.9 \\
                \midrule

        Class Specific (CS) & \textbf{84.9} & 83.6 \\
        Our CS hybrid (CSh) & 84.7 & \textbf{85.4} \\                    \midrule

        Cluster \& Separation (CLSEP) & 83.4 & 77.4 \\
        Subspaces Separation (SUB) & \textbf{83.7} & 84.1 \\
        Orthogonality (ORTHO) & 83.3 & 85.4 \\
        Region Assignment (ASSIGN) & \textbf{83.7} & \textbf{86.5} \\
        \bottomrule
    \end{tabularx}
    \caption{Performance with different  regularizations applied on the two part models on the CUB dataset.}
    \label{tab:accuracy_regularizations}
\end{table}

\paragraph{Binary/ternary parts}


\autoref{tab:binter} shows the performance of binary and ternary parts as well as the activation regularized versions. The results also indicate the performance when varying the number of parts from 20 to 4,000.
We observe that reducing the number of parts down to 100 has little impact on performance, except for the base dense model, but reducing further degrades the results.
With few parts, the ternary parts provide better performance as the expression space is larger.
We also observe that the proposed regularization maintains the performance, or slightly improves it for dense, and activates fewer parts for simpler explanations, see supplementary.

In \autoref{tab:binaryCS}, we combine Binary parts with the Class specific and CS hybrid regularizations, which provide a slight improvement. We note that CS requires at least one part per class and 2 parts per class for CSh.
%
Finally, \autoref{tab:binter} also provides insight on the effect of the number of parts on our base model, without regularization or quantization.
More results are provided in supplementary. 

\begin{table}[t]
    \centering
    \footnotesize
    \setlength{\tabcolsep}{3pt}
    \begin{tabularx}{\columnwidth}{@{} X *{6}{>{\centering\arraybackslash}p{1.2cm}} @{}}
        \toprule
        \textbf{\# of Parts}  & \textbf{Binary} & \textbf{Binary+$l1$} & \textbf{Ternary} & \textbf{Ternary+$l1$} & \textbf{Base} \\
        \midrule
                \multicolumn{6}{c}{\textbf{Dense parts}}    \\
\midrule
        20  & 78.8 & 78.9 & 81.7 & 82.9 & 81.2 \\
        50  & 82.4 & 83.0 & 83.5 & 83.2 &  83.2 \\
        100 & 83.1 & 84.0 & 83.2 & 83.7 &  83.5 \\
        200 & 83.4 & 83.8 & 83.8 & 84.0 &  83.4 \\
        1,000 & 83.4 & 84.4 & 82.3 & 84.1 &  84.2 \\
        2,000 & 82.5 & 84.5 & 81.9 & 83.2 &  83.0 \\ 

        4,000 & 82.7 & 84.7 & 81.6 & 84.6 &  83.3 \\
\midrule
        \multicolumn{6}{c}{\textbf{Regional parts}}    \\

                \midrule
        20 & 81.0 & 81.3 & 81.4 & 81.0 & 81.5 \\
        50 & 82.4 & 81.7 & 83.0 & 81.6 & 81.2 \\
        100 & 84.0 & 83.3 & 84.3 & 82.7 & 81.0 \\
        200 & 84.0 & 83.6 & 83.6 & 84.1 & 81.9 \\
        1,000 & 84.5 & 84.2 & 85.2 & 85.1 & 84.7\\
        2,000 & 84.4 & 84.0 & 84.8 & 84.3 & 85.2 \\
        4,000 & 84.6 & 83.7 & 85.1 & 84.6 & 85.9\\
        
        \bottomrule
    \end{tabularx}
    \caption{Results for various number of parts for the base model, with binary, and ternary activations, and with $l1$ on CUB.}
    \label{tab:binter}
\end{table}

\begin{table}[t]
    \centering
    \footnotesize
    \setlength{\tabcolsep}{3pt}
    \begin{tabularx}{\columnwidth}{@{} X *{5}{>{\centering\arraybackslash}p{1.8cm}} @{}}
        \toprule
        \textbf{\# of parts} & \textbf{Binary} & \textbf{Binary CS} & \textbf{Binary CSh}\\
        \midrule
        200 & 83.4 & 84.0 & - \\
        1,000 & 83.4 & 84.2 & 83.8 \\
        2,000 & 82.5 & 83.7 & 84.1 \\
        4,000 & 82.7 & 84.0 & 82.8 \\
        \bottomrule
    \end{tabularx}
    \caption{Results of the binary dense parts combined with Class Specific and CS hybrid regularizations.}
    \label{tab:binaryCS}
\end{table}


\paragraph{Explainability} 
\autoref{tab:interpretability_PI_PD} presents the results of our explainability metrics Part Insertion/Deletion in the part activation vector (PI/PD) or in the features (PIf/PDf). The metrics are averaged over the test set of CUB and are provided for the base and binary models with 4,000 parts. The ground truth category is used to compute explainability metrics, in order to help the comparison across models.
PI and PD focus on a small percentage of the most important parts and thus Class Specific largely outperforms other methods on these metrics. 
Our quantization has a strong effect on regional parts with a large increase in PI/PD. This effect is very limited on dense parts.
Regarding PIf, Ortho, Assign, Binary, and Ternary give high performance.
CLSEP performs the worst on PIf, but is the best on PDf.
As for accuracy in \autoref{tab:accuracy_regularizations}, no constraint dominates and we observe pros and cons, such as part specificity, redundancy, orthogonality, spread.



Then, we provide a set of standard XAI metrics \cite{opticam}: Average Drop (AD), Average Gain (AG), Average Increase (AI), Insertion (I), Deletion (D), for our two proposed saliency maps, based on the contribution or gradient of parts, in \autoref{tab:metrics_saliency_maps}. The base and binary dense and regional models with 4,000 parts are evaluated on CUB. We observe that the contribution saliency maps largely outperform the gradient-based ones in almost all the configurations.
Moreover, AD, AG, and AI offer in general low performance while Insertion/Deletion are much better. We assume this is due to the fact that our saliency maps are very sparse and only activate a few regions.
Indeed AD, AG, and AI apply the saliency map as a mask and measure change in prediction, while I/D insert/delete the pixels in contributing order.

\begin{table}[t]
    \centering
    \footnotesize
    \setlength{\tabcolsep}{2.8pt}
    \begin{tabularx}{\columnwidth}{@{} X *{8}{c} @{}}
        \toprule
        & \multicolumn{4}{c}{\textbf{Dense parts}} & \multicolumn{4}{c}{\textbf{Regional parts}} \\
        \cmidrule(lr){2-5} \cmidrule(lr){6-9}
        \textbf{Variants} & \textbf{PI}$\uparrow$ & \textbf{PD}$\downarrow$ & \textbf{PIf}$\uparrow$ & \textbf{PDf}$\downarrow$ & \textbf{PI}$\uparrow$ & \textbf{PD}$\downarrow$ & \textbf{PIf}$\uparrow$ & \textbf{PDf}$\downarrow$ \\
        \midrule
        Base & 12.5 & 59.4 & 51.4 & 11.2 & 25.9 & 95.6 & 91.9 & 27.3 \\
        \midrule
        CS & \textbf{46.9} & \textbf{25.7} & 76.9 & 12.8 & \textbf{88.1} & \textbf{32.9} & 75.3 & 30.4 \\
        CLSEP & 10.0 & 66.0 & 28.1 & \textbf{9.7} & 25.2 & 90.0 & 42.2 & \textbf{18.9} \\
        SUB & 12.5 & 59.4 & 51.8 & 11.0 & 57.3 & 92.4 & \textbf{93.3} & 23.5 \\
        ORTHO & 8.3 & 85.4 & \textbf{98.3} & 19.1 & 27.3 & 95.9 & 92.8 & 33.0 \\
        ASSIGN & 8.2 & 86.2 & 98.2 & 19.3 & 25.9 & 95.9 & 92.4 & 28.5 \\
        Binary & 11.9 & 64.5 & 97.5 & 23.1 & 70.2 & 50.9 & 89.0 & 44.4 \\
        Ternary & 11.9 & 63.7 & 95.9 & 39.1 & 56.0 & 73.5 & 89.7 & 25.6 \\
        \bottomrule
    \end{tabularx}
    \caption{Explainability results of our part models with various constraints measured with Part Insertion/Deletion metrics on CUB.}
    \label{tab:interpretability_PI_PD}
\end{table}

\begin{table}[t]
    \centering
    \footnotesize
    \setlength{\tabcolsep}{3pt}
    \begin{tabularx}{\columnwidth}{@{} X c *{5}{>{\centering\arraybackslash}p{0.9cm}} @{}}
        \toprule
        \textbf{model} & \textbf{method} & \textbf{AD} $\downarrow$ & \textbf{AG} $\uparrow$ & \textbf{AI} $\uparrow$ & \textbf{I} $\uparrow$ & \textbf{D} $\downarrow$ \\
        \midrule
        \multirow[c]{2}{*}{dense} & contrib & 40.7 & 5.2 & 18.0 & 53.8 & 6.2 \\
                               & grad    & 58.4 & 2.4 & 10.4 & 57.1 & 4.9\\
        \midrule
        \multirow[c]{2}{*}{regional} & contrib & 19.0 & 6.6 & 17.2 & 80.4 & 3.5\\
                                  & grad  & 68.9 & 2.3 & 8.9 & 64.8 & 20.9\\
        \midrule
        \multirow[c]{2}{*}{dense bin.} & contrib & 57.1 & 2.9 & 11.6 & 56.4 & 5.1\\
                                    & grad    & 63.1 & 2.4 & 9.8 & 53.6 & 6.8\\
        \midrule
        \multirow[c]{2}{*}{regional bin.} & contrib & 87.8 & 0.2 & 4.9 & 55.2 & 20.4 \\
                                       & grad    & 93.2 & 0.0 & 4.8 & 48.2 & 30.0 \\
        \bottomrule
    \end{tabularx}
    \caption{XAI metrics on the proposed contribution- and gradient-based saliency maps for two base and binary models on CUB.}
    \label{tab:metrics_saliency_maps}
\end{table}



\subsection{Qualitative visualizations} 

\begin{figure}[h!]
    \centering
    \includegraphics[width=0.48\textwidth]{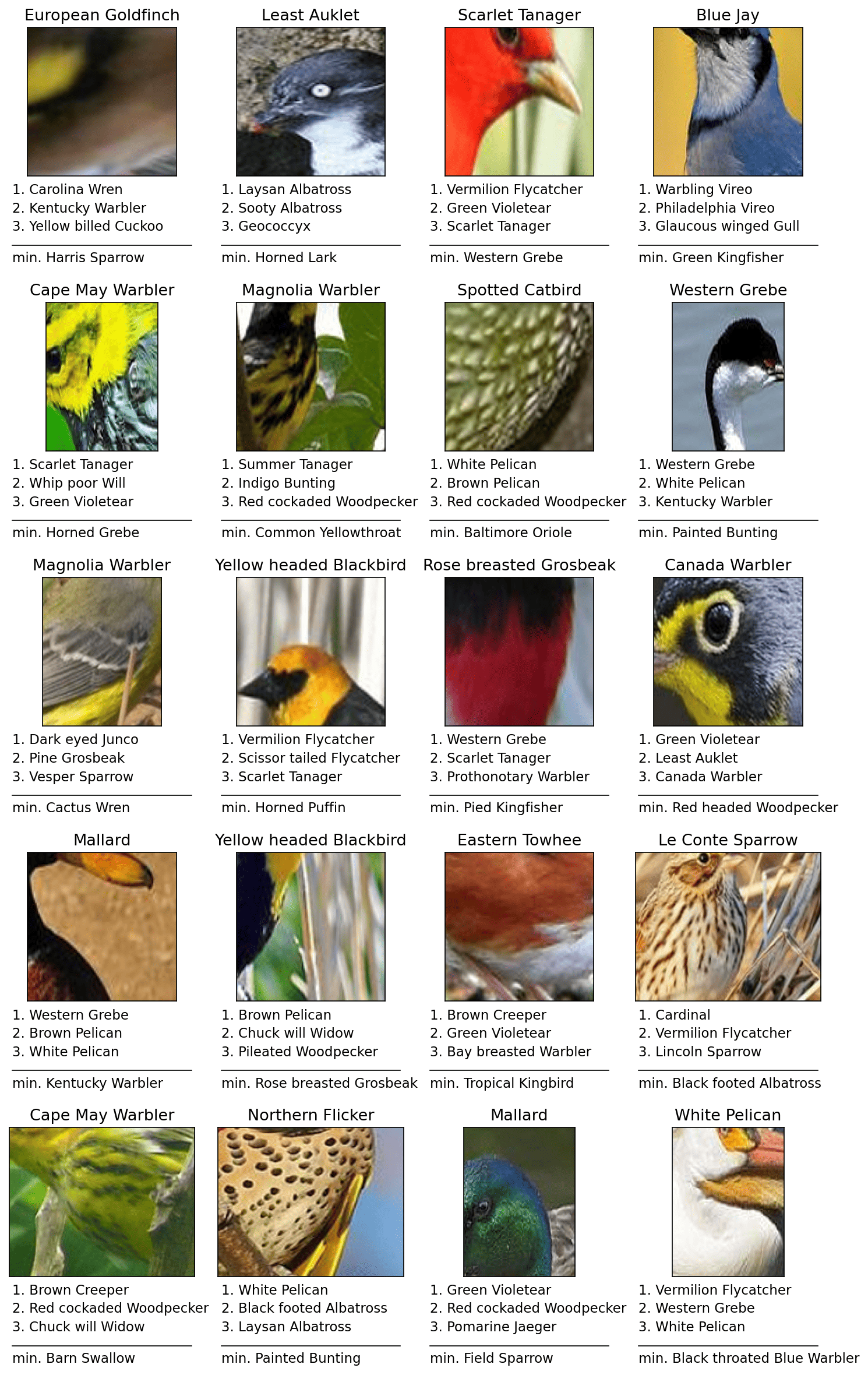}
    \caption{Visualization of the 20 parts of our binary regional part model, the 3 classes having the larger weight for its decision, and the class with lowest weight.}
    \label{fig:class}
\end{figure}

\begin{figure}[h!]
    \centering
    \includegraphics[width=0.48\textwidth]{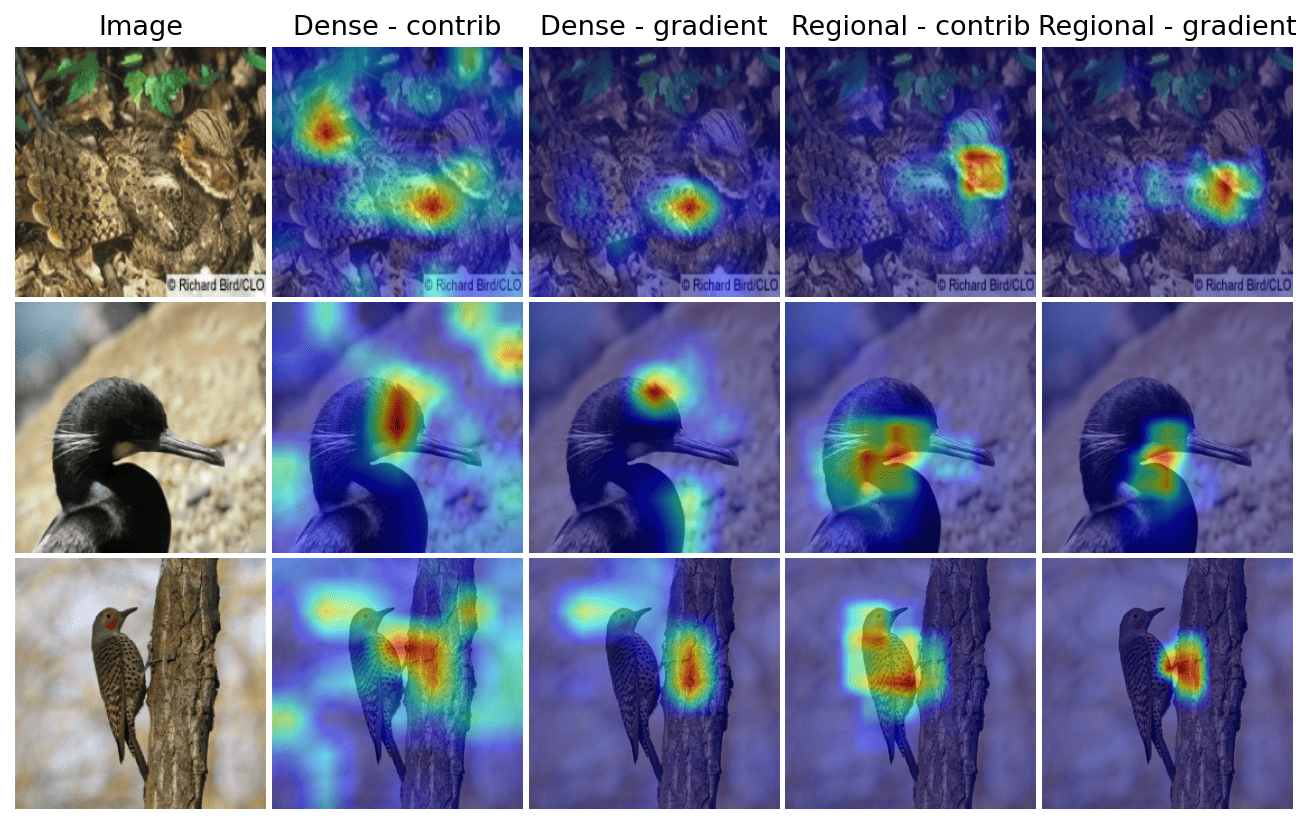}
    \caption{Proposed contribution- and gradient-based saliency maps for dense and regional part models with 4,000 parts }
    \label{fig:saliency_map}
\end{figure}

We provide several types of visualization to explain the model's reasoning. \autoref{fig:bin} presents a decision example for the binary regional part model with only 20 parts. These 20 parts are visualized in \autoref{fig:class} together with the three categories that rely the most on each part and the category that is the most negatively influenced by it.
This means that part 2, showing the red head of a 
scarlet tanager, is the best part to discriminate a vermilion flycatcher (another red bird) from a western grebe (a black and white bird shown in part 7). Part 7 best discrimates Western Grebe from painted bunting (a very colorful little bird).
Finally, we show our proposed contribution and gradient saliency maps that highlight important regions for a decision, see \autoref{fig:saliency_map}.
As we see, all saliency maps focus on sparse regions and the gradient focus on fewer and smaller regions than contribution.






\section{Conclusion}

This work studies interpretable image classification models that are transparent, or explainable-by-design.
We present a unified part-based model where one can easily change backbone, part extraction, regularization and quantization.
This model shows improved performance compared to standard finetuning on two fine-grained image classification datasets.
More importantly, the model provides a transparent decision, based on part activation.
We show that reducing drastically the number of parts and constraining the activation to be binary or ternary allows for very simple explanations of deep learning models.

\pagebreak
\ 
\goodbreak

\section*{Acknowledgments}
This work received funding from the ANR-24-CPJ1-0126-01 project and access to the HPC resources of IDRIS under the allocations 2025-AD010617001 and 2026-AD011017295 made by GENCI.

\section*{LLM Usage Statement}
Anthropic Claude was used to improve the paper writing, to assist with coding, and to help generate figures.
All technical ideas, experiments, analyzes, and scientific claims were conceived, executed, and verified by the authors, who are fully responsible for accuracy, claims, and ethical compliance.

{
    \small
    \bibliographystyle{ieeenat_fullname}
    \bibliography{main}
}


\clearpage
\appendix

\twocolumn[\begin{@twocolumnfalse}
    \begin{center}
        {\LARGE\sc More transparency on transparent image classification models\par}
        \vskip 0.1in
        {\large\scshape Supplementary Material\par}
        \vskip 0.15in
    \end{center}
    \vspace{0.4cm}
\end{@twocolumnfalse}]

\newpage


In this supplementary material, we provide complementary details, results, ablations, and visualizations on our work: 
\emph{More transparency on transparent image classification models}

\section{Implementation details}


\subsection{Training} 
We provide several hyperparameters and settings in \autoref{tab:hyperparameters}.
We note several differences in the setting between dense and regional parts. Regional parts use a larger resolution on the uncropped datasets and require more computation. Thus, the batch size and epochs are reduced for the regional model.
Finally, the computation of regional parts is about three to four times longer than dense parts.

\begin{table}[ht]
    \centering
    \footnotesize 
    \setlength{\tabcolsep}{3.5pt} 
    \begin{tabularx}{\columnwidth}{@{} X c c c @{}}
        \toprule
        \textbf{Hyperparameter} & \textbf{Baseline} & \textbf{Dense} & \textbf{Regional} \\
        \midrule
        Optimizer & AdamW & AdamW & AdamW \\
        Base LR & $10^{-3}$ & $10^{-4}$ & $10^{-3}$ \\
        LR Scheduler & \multicolumn{3}{c}{StepLR (0.1 decay / 25\% ep.)} \\
        Batch Size & 256 & 256 & 64 \\
        Max. Epochs & 150 & 40 & 20 \\
        Early Stopping & \multicolumn{3}{c}{Patience = 10 ep. ($\Delta = 0$)} \\
        Weight Decay & 0 & 0 & 0 \\
        \midrule
        \textbf{Architecture \& Data} & & & \\
        \midrule
        Resolution & $224^2$ & $224^2$ & $544^2$ \\
        Cropping & BBox & BBox & Full \\
        Mixup & No & Yes & No \\
        Unfreeze (epochs) & 10 & 10 & 2 \\
        Unfreeze (\# blocks) & 2 & 2 & 2 \\
        \midrule
        \textbf{Training time} & & & \\
        \midrule
        Time & $\approx5-7$h & $\approx3-5$h & $\approx10-20$h \\
        \bottomrule
    \end{tabularx}
    \caption{Summary of hyperparameters and experimental settings.}
    \label{tab:hyperparameters}
\end{table}

\subsection{Details on previous works}

In the following, we summarize the constraints imposed on the other part-based methods, see \autoref{tab:constraints_sota}. This table aims at showing the alignment between our model's constraints and the literature. Our model allows plugging in and out each regularization, depending on the desired properties for parts.

\begin{table}[H]
    \centering
    \footnotesize
    \setlength{\tabcolsep}{3pt}
    \begin{tabularx}{\columnwidth}{@{} X *{5}{>{\centering\arraybackslash}p{1cm}} @{}}
        \toprule
        \textbf{Model}
         & \textbf{CS}
        & \textbf{ORTHO}
        & \textbf{ASSIGN}
        & \textbf{CLSEP}
        & \textbf{SUB}\\
        \midrule
        ProtoPNet \cite{DBLP:journals/corr/abs-1806-10574}  & \checkmark &  &  & \checkmark &   \\
        ProtoPool \cite{DBLP:journals/corr/abs-2112-02902}  & \checkmark & \checkmark\textsuperscript{a} &  & \checkmark &   \\
        ProtoPShare \cite{DBLP:journals/corr/abs-2011-14340} & \checkmark &  &  & \checkmark &   \\
        TesNet   \cite{9709918}   & \checkmark & \checkmark\textsuperscript{b} &  & \checkmark & \checkmark \\
        PIP-Net   \cite{Nauta_2023_CVPR}  & \checkmark\textsuperscript{c} &  &  &  &   \\
        DP-Net   \cite{Sicre_2023}   & \checkmark & \checkmark & \checkmark &  &  \\
        \bottomrule
    \end{tabularx}
    \caption{Constraints used by previous part-based models.
    \textsuperscript{a}~Orthogonality of the slot distributions of each class, not of each part.
    \textsuperscript{b}~Orthogonality between the prototypes of each class.
      \textsuperscript{c}~Non-negative class weights (ReLU) instead of an explicit CS loss.}
    \label{tab:constraints_sota}
\end{table}


\section{Complementary experiments}

\subsection{Transformer backbone}

We present the results obtained for the SwinTransformer Tiny backbone, for regularized and quantized versions, see \autoref{tab:swinT}.
We observe a similar trend as for the ResNet.
Class Specific outperforms the other regularizations for the dense model and ORTHO and ASSIGN are the best regularizations for regional parts.

\begin{table}[H]
    \centering
    \footnotesize
    \setlength{\tabcolsep}{6pt}
    \begin{tabularx}{\columnwidth}{@{} X *{2}{>{\centering\arraybackslash}p{1.8cm}} @{}}
        \toprule
        \textbf{Variants} & \textbf{Dense parts} & \textbf{Regional parts} \\
        \midrule
        Base & 89.3 & 89.6 \\
                \midrule

        Class Specific (CS) & \textbf{88.3} & 87.6 \\

        Cluster \& Separation (CLSEP) & \textbf{88.3} & 87.2 \\
        Subspaces Separation (SUB) & 88.0 & 88.1 \\
        Orthogonality (ORTHO) & 87.7 & \textbf{89.5} \\
        Region Assignment (ASSIGN) & 87.9 & 89.4 \\
        \midrule
        Our Binary & 89.1 & 87.5 \\
        Our Ternary & 89.0 & 88.3 \\
        \bottomrule
    \end{tabularx}
    \caption{Various regularizations applied on the dense and regional part models (4000 parts) with SwinT Tiny as backbone on CUB.}
    \label{tab:swinT}
\end{table}




\subsection{Explainability}

More experiments with our proposed explainability metrics, on models with 20 parts, are provided.
We adapted PI/PD by inserting/deleting parts one by one, as there are only 20 parts.
We observe that adding the $l1$ regularization on the binary and ternary parts improves PI/PD for both models. We do not observe the same trend on PIf/PDf.
For dense parts, the quantized models are better on PIf and worse on PDf. For regional parts the quantized models are better on both metrics.


\begin{table}[H]
    \centering
    \footnotesize
    \setlength{\tabcolsep}{2.8pt} 
    \begin{tabularx}{\columnwidth}{@{} X *{8}{c} @{}}
        \toprule
        & \multicolumn{4}{c}{\textbf{Dense parts}} & \multicolumn{4}{c}{\textbf{Regional parts}} \\
        \cmidrule(lr){2-5} \cmidrule(lr){6-9}
        \textbf{Variants} & \textbf{PI}$\uparrow$ & \textbf{PD}$\downarrow$ & \textbf{PIf}$\uparrow$ & \textbf{PDf}$\downarrow$ & \textbf{PI}$\uparrow$ & \textbf{PD}$\downarrow$ & \textbf{PIf}$\uparrow$ & \textbf{PDf}$\downarrow$ \\
        \midrule
        Base 20p & 68.5 & 26.6 & 84.3 & 35.0 & 92.4 & 13.9 & 92.2 & 52.4 \\
        \midrule
        Binary 20p & 72.3 & 09.9 & 98.6 & 50.0 & 61.7 & 07.7 & 94.9 & 34.6 \\
        Binary 20p + \emph{l1} & 77.2 & 08.7 & 98.6 & 52.1 & 64.5 & 07.2 & 94.7 & 35.4 \\
        \midrule
        Tern. 20p & 53.8 & 17.1 & 97.7 & 45.3 & 68.3 & 18.8 & 93.8 & 29.9 \\
        Tern. 20p + \emph{l1} & 61.2 & 14.4 & 97.7 & 45.4 & 74.6 & 11.9 & 92.7 & 28.4 \\
        \bottomrule
    \end{tabularx}
    \caption{Explainability results of our part models with 20 parts and with various quantizations and constraints on CUB.}
    \label{tab:interpretability_PI_PD_suppl}
\end{table}

\subsection{CARS dataset}

We now report results for more backbones on the CARS dataset, see \autoref{tab:backbones_cars}. We observe the same trend as for CUB. For all backbones except Mamba Vision, the regional parts is better than the dense parts. Moreover, dense parts always perform better than the baseline finetuning.

\begin{table}[h]
    \centering
    \footnotesize
    \setlength{\tabcolsep}{6pt}
    \begin{tabularx}{\columnwidth}{@{} X *{3}{>{\centering\arraybackslash}p{1.8cm}} @{}}
        \toprule
        \textbf{Model} & \textbf{Baseline} & \textbf{Dense parts} & \textbf{Regional parts} \\
        \midrule
        \multicolumn{4}{c}{\textbf{CARS}}    \\
                \midrule
        ResNet-50    & 90.7 & 90.9 & \textbf{93.1} \\
        DenseNet-161 & 91.2 & 91.8 & \textbf{93.5} \\
                \midrule
        SwinT       & 92.3 & 92.8 & \textbf{93.5} \\
        Mamba Vision& 92.0 & \textbf{93.4} & 92.0 \\
        \bottomrule
    \end{tabularx}
    \caption{Performance obtained for standard finetuning, dense parts, and regional parts with different convolutional and transformer backbones, on the CARS dataset.}
    \label{tab:backbones_cars}
\end{table}




\subsection{Combining regularizations}

In the following, we show the results obtained when combining multiple regularizations on the dense part model. For this model, we see that CS+SUB and ORTHO+ASSIGN are the best duos. Combining all regularizations also works well, but using CS alone has the best performance.

\begin{table}[H]
    \centering
    \footnotesize
    \setlength{\tabcolsep}{6pt}
    \begin{tabularx}{\columnwidth}{@{} X *{1}{>{\centering\arraybackslash}p{1.8cm}} @{}}
        \toprule
        \textbf{Variants} & \textbf{Dense parts} \\
        \midrule
        Base & 83.3\\
        CS & 84.9 \\
        \midrule
        CS + CLSEP & 81.6\\
        CS + SUB  & 84.7\\
        CS + ORTHO & 82.7\\
        CS + ASSIGN & 82.4\\
        ORTHO + ASSIGN & 83.6\\
        CS + CLSEP + SUB & 81.1\\
        CS + CLSEP + SUB + ORTHO + ASSIGN & 84.0\\
        \bottomrule
    \end{tabularx}
    \caption{Results when combining regularizations on the dense part model (4000 parts) on CUB.}
    \label{tab:combined_regularizations}
\end{table}

\subsection{CS hybrid regularization}

To further improve our proposed Class Specific hybrid (CSh) regularization, we propose to enforce a positive contribution to categories for the CS parts.
This is achieved by an extra regularizing term putting an $l1$ penalization on the class specific negative weights.
\autoref{tab:CShr} shows the results of this regularization, which enforces half of the parts to be class specific with positive contributions.

\begin{table}[H]
    \centering
    \footnotesize
    \setlength{\tabcolsep}{6pt}
    \begin{tabularx}{\columnwidth}{@{} X *{2}{>{\centering\arraybackslash}p{1.8cm}} @{}}
        \toprule
        \textbf{Variants} & \textbf{Dense parts} & \textbf{Regional parts} \\
        \midrule
       CS & 84.9 & 83.6 \\
       Our CS hybrid (CSh) & 84.7 & 85.4 \\
       Our CS hybrid regularized (CShr) & 83.9 & 85.5 \\
        \bottomrule
    \end{tabularx}
    \caption{Results of CS-based regularizations on the two part models on the CUB dataset.}
    \label{tab:CShr}
\end{table}

\section{Carbon footprint}

Interestingly, we compute the carbon emissions generated by various model trainings, see \autoref{tab:co2}. These calculations are performed with CodeCarbon\footnote{\url{https://codecarbon.io/}}. We add that the entire project reached about 124 kg of CO$_2$ emissions with respect to the total usage of the cluster. \autoref{tab:co2} also shows the average computation time per model. We note that these times include a phase of exploration with varying models.

\begin{table}[H]
    \centering
    \footnotesize
    \setlength{\tabcolsep}{4pt}
    \begin{tabularx}{\columnwidth}{@{} X *{5}{>{\centering\arraybackslash}p{1.0cm}} @{}}
        \toprule
        & & \multicolumn{2}{c}{\textbf{CO$_2$ (kg)}} & \multicolumn{2}{c}{\textbf{Time (h)}} \\
        \cmidrule(lr){3-4} \cmidrule(lr){5-6}
        \textbf{Models} & \textbf{Runs} & \textbf{Total} & \textbf{Mean} & \textbf{Total} & \textbf{Mean} \\
        \midrule
        Baseline       & 34  & 2.361  & 0.069 & 178.6   & 5.3  \\
        Dense parts    & 622 & 29.631 & 0.048 & 2,046.6 & 3.3  \\
        Regional parts & 152 & 24.809 & 0.163 & 1,701.9 & 11.2 \\
        \midrule
        Total          & 808 & 56.801 & 0.070 & 3,927.1 & 4.9  \\
        \bottomrule
    \end{tabularx}
    \caption{CO$_2$ emissions  and training time of all experiments, per model type. Mean values are given per run.}
    \label{tab:co2}
\end{table}

\section{Ablation}

\subsection{Variance over multiple runs}

Previous results are computed on a single run.
We now compute accuracy intervals (with standard deviation) over multiple runs, see \autoref{tab:seeds}. We can see that the variance is higher in general for model with fewer parts and that the regional model has in general lower variance.
The base models are averaged over 3 seeds, but binary and ternary models use 5 seeds.


\begin{table}[H]
    \centering
    \footnotesize
    \setlength{\tabcolsep}{6pt}
    \begin{tabularx}{\columnwidth}{@{} X *{3}{>{\centering\arraybackslash}p{1.8cm}} @{}}
        \toprule
        \textbf{Variants} & \textbf{\# of parts} & \textbf{Dense parts} & \textbf{Regional parts} \\
        \midrule
        Base    & 4,000 & 83.7 $\pm$ 0.5 & 86.0 $\pm$ 0.3 \\
        Binary  & 20    & 78.0 $\pm$ 0.8 & 80.6 $\pm$ 0.4 \\
        Ternary & 20    & 81.2 $\pm$ 0.3 & 81.1 $\pm$ 0.6 \\
        \bottomrule
    \end{tabularx}
    \caption{Accuracy (\%, mean $\pm$ standard deviation) over several random seeds for the base, binary and ternary part models on CUB.}
    \label{tab:seeds}
\end{table}

\subsection{Part pooling}

We now study alternative pooling methods for computing the part score. In most part models, only max-pooling is used and we evaluate the following: 

\begin{itemize}
    \item Max-pooling.
    \item Average-pooling.
    \item Subtraction of Max-pooling and Average-pooling, corresponding to the \emph{focal similarity} from ProtoPool \cite{DBLP:journals/corr/abs-2112-02902}.
    \item Concatenation of Max-pooling and Average-pooling.
\end{itemize}

\begin{table}[H]
    \centering
    \footnotesize
    \setlength{\tabcolsep}{3.5pt}
    \begin{tabularx}{\columnwidth}{@{} X *{4}{c} @{}}
        \toprule
        \textbf{Method} & \textbf{Max} & \textbf{Average} & \textbf{Subtraction} & \textbf{Concatenation} \\
        \midrule
        Base & 82.5 & 77.0 & 82.6 & 79.5 \\
        \bottomrule
    \end{tabularx}
    \caption{Results for various pooling applied to compute the part scores for the dense parts, on CUB.}
    \label{tab:Pooling}
\end{table}

\subsection{Uncropped datasets}

As mentioned in the main paper, dense models are evaluated on cropped images and regional models on full images. 
We now provide the results for both models on both types of datasets, see \autoref{tab:cropping_CARS}.
We observe that cropping provides a large improvement for the baseline and dense parts, but not for the regional parts.
Regional parts remain higher than dense parts, which are higher than the baseline finetuning.


\begin{table}[H]
    \centering
    \footnotesize
    \setlength{\tabcolsep}{6pt}
    \begin{tabularx}{\columnwidth}{@{} X *{3}{>{\centering\arraybackslash}p{1.7cm}} @{}}
        \toprule
        \textbf{Images} & \textbf{Baseline} & \textbf{Dense parts} & \textbf{Regional parts} \\
        \midrule
                        \multicolumn{4}{c}{\textbf{CUB}}    \\
\midrule
        Full & 74.7 & 77.6 & 85.9 \\
        Cropped & 82.0 & 83.3 & 83.6 \\
        \midrule
                \multicolumn{4}{c}{\textbf{CARS}}    \\
\midrule
        Full & 82.4 & 87.5 & 93.1 \\
        Cropped & 90.7 & 90.9 & 92.6 \\
        \bottomrule
    \end{tabularx}
    \caption{Results on cropped and uncropped datasets with baseline and our two part models on CUB and CARS.}
    \label{tab:cropping_CARS}
\end{table}

\subsection{Impact of FineTuning}

Next, we report performance when training our part models without finetuning the backbone, for the dense model, see \autoref{tab:dense_frozen_backbone}. 
This result show how important is the finetuning with 7\% to 22\% improvement in accuracy.

\begin{table}[H]
    \centering
    \footnotesize
    \setlength{\tabcolsep}{3pt}
    \begin{tabularx}{\columnwidth}{@{} X *{6}{>{\centering\arraybackslash}p{0.8cm}} @{}}
        \toprule
        \textbf{\# of parts} & \textbf{20} & \textbf{100} & \textbf{200} & \textbf{1000} & \textbf{2000} & \textbf{4000} \\
        \midrule
                Dense parts w/ FT & 81.2 & 83.5 & 83.4 & 84.2 & 83.0 & 83.3 \\
        Dense parts no FT & 59.0 & 70.6 & 73.2 & 76.4 & 76.2 & 75.9 \\
        \bottomrule
    \end{tabularx}
    \caption{Results of the dense part model with and without the finetuning of the ResNet-50 backbone  on CUB.}
    \label{tab:dense_frozen_backbone}
\end{table}

\subsection{Augmentations}

Several augmentations are applied during learning and we simply follow the protocol used in earlier works \cite{DBLP:journals/corr/abs-1806-10574}.
We perform rotations, skew, shear. Furthermore, horizontal flips can be applied with a 50\% probability to reach around 180,000 training images. During the training, a Mixup transformation is also applied to the raw images, as introduced in~\cite{zhang2018mixupempiricalriskminimization}.
\autoref{tab:Augmentation_CUB} shows that augmentations largely improve the performance on baseline and part models.

\begin{table}[H]
    \centering
    \footnotesize
    \setlength{\tabcolsep}{6pt}
    \begin{tabularx}{\columnwidth}{@{} X *{2}{>{\centering\arraybackslash}p{1.7cm}} @{}}
        \toprule
       \textbf{Variants} & \textbf{Baseline} & \textbf{Dense parts} \\
        \midrule
     Aug & 82.0 & 83.3 \\
        No Aug & 79.3 & 71.4 \\
        \bottomrule
    \end{tabularx}
    \caption{Results with and without data augmentation on a baseline and a part model on CUB.}
    \label{tab:Augmentation_CUB}
\end{table}

\subsection{Region number}

Regarding regional parts, we extract a fixed set of 500 random regions, and pool a representation for each of them. These random regions are extracted from a  $H \times W \times D$ dimensional feature maps, where the input image resolution is $544\times 544$ and $H=W=17$. In our case, the same box coordinates are used for every image.
We now ablate over the number of random regions extracted for the regional parts, see \autoref{tab:ablation_regional}. We observe that reducing the number of regions slightly decreases the performance. Keeping 100 or 200 regions would reduce the computation at a very low cost of accuracy.

\begin{table}[H]
    \centering
    \footnotesize
    \setlength{\tabcolsep}{6pt}
    \begin{tabularx}{\columnwidth}{@{} X *{2}{>{\centering\arraybackslash}p{1.6cm}} @{}}
        \toprule
        \textbf{Models} &  \textbf{\# of regions} & \textbf{Accuracy} \\
        \midrule
        Base      & 500 & 85.9 \\
        Base       & 200 & 85.7 \\
        Base       & 100 & 85.4 \\
        \bottomrule
    \end{tabularx}
    \caption{Ablation over the number of extracted regions on the regional part model on CUB.}
    \label{tab:ablation_regional}
\end{table}

\subsection{Feature compression}

In our dense model, a $1\times 1$ convolutional layer is applied to reduce the dimension to 128 dimensions, as in previous works.
We now evaluate various numbers of filters on the convolutional layer, see \autoref{tab:ablation_add_on}.
We see that reducing the number of filters has very little effect on performance and largely reduces the volume of the feature maps.

\begin{table}[H]
    \centering
    \footnotesize
    \setlength{\tabcolsep}{3pt}
    \begin{tabularx}{\columnwidth}{@{} X *{5}{>{\centering\arraybackslash}p{1.0cm}} @{}}
        \toprule
        \textbf{Add-on channels} & \textbf{64} & \textbf{128} & \textbf{256} & \textbf{512} & \textbf{2048} \\
        \midrule
        Accuracy (\%) & 82.7 & 83.0 & 82.7 & 82.6 & 83.1 \\
        \bottomrule
    \end{tabularx}
    \caption{Ablation over the number of channels in the convolutional layer of the dense part model on CUB.}
    \label{tab:ablation_add_on}
\end{table}






\subsection{Prototype alignment}

In several previous works, there is an alignment step during learning. Specifically, latent parts are first learned. Then, each filter is replaced by the most similar region descriptor in the train set. The classification layer is finally finetuned.
Here we show the impact of prototype alignment in our part models. The part activations compute a similarity between a feature map location or a region and a region from the train set. In our case, we compute the cosine similarity and show the performance when replacing latent filters  before and after finetuning, see \autoref{tab:prototypes_impact}. We compute these scores for the ASSIGN and ORTHO regularization, as these enforce $l2$ normalized part filters. As we see, we lose around 1\% accuracy for dense parts and about 3\% for regional parts.

\begin{table}[H]
    \centering
    \footnotesize
    \setlength{\tabcolsep}{6pt}
    \begin{tabularx}{\columnwidth}{@{} X *{6}{>{\centering\arraybackslash}p{.5cm}} @{}}
        \toprule
        & \multicolumn{3}{c}{\textbf{Dense parts}} & \multicolumn{3}{c}{\textbf{Regional parts}} \\
        \cmidrule(lr){2-4} \cmidrule(lr){5-7}
        \textbf{Variants} & \textbf{Parts} & \textbf{Proj} & \textbf{FT} & \textbf{Parts} & \textbf{Proj} & \textbf{FT} \\
        \midrule
        ORTHO & 83.3 & 31.2 & 82.1 & 85.4 & 00.7 & 82.5 \\
        ASSIGN & 83.7 & 34.7 & 82.9 & 86.5 & 01.3 & 83.2 \\
        \bottomrule
    \end{tabularx}
    \caption{Impact of the prototypes alignment on the models with a fine-tuning of the last linear layer. Parts: Our model, Proj: Performance after the alignment of prototypes, FT: Performance after the fine-tuning of the linear layer.}
    \label{tab:prototypes_impact}
\end{table}

\subsection{Binary/ternary regularizations}




Now, we show how the $l1$ regularization on the binary/ternary parts for various number of dense and regional parts, effectively reduces the number of activated parts, see \autoref{tab:binary_l1impact} and \autoref{tab:ternary_l1impact}. Indeed, we present the original accuracy table together with the percentage of zero values for binary, and of zero and one for ternary.
We can see that the percentage of zero values is increased by a larger margin when models have more parts.


\begin{table}[H]
    \centering
    \footnotesize
    \setlength{\tabcolsep}{3pt}
    \begin{tabularx}{\columnwidth}{@{} X *{4}{>{\centering\arraybackslash}p{1.25cm}} @{}}
        \toprule
        & \multicolumn{2}{c}{\textbf{Binary}} & \multicolumn{2}{c}{\textbf{Binary+$l1$}} \\
        \cmidrule(lr){2-3} \cmidrule(lr){4-5}
        \textbf{\# of Parts} & \textbf{Acc.} & \textbf{\% of 0} & \textbf{Acc.} & \textbf{\% of 0} \\
        \midrule
        \multicolumn{5}{c}{\textbf{Dense parts}} \\
        \midrule
        20    & 78.8 & 50.0 & 78.9 & 59.0 \\
        50    & 82.4 & 50.0 & 83.0 & 63.0 \\
        100   & 83.1 & 54.0 & 84.0 & 73.0 \\
        200   & 83.4 & 58.0 & 83.8 & 80.0 \\
        1,000 & 83.4 & 59.0 & 84.4 & 89.0 \\
        2,000 & 82.5 & 62.0 & 84.5 & 91.0 \\
        4,000 & 82.7 & 66.0 & 84.7 & 92.0 \\
        \midrule
        \multicolumn{5}{c}{\textbf{Regional parts}} \\
        \midrule
        20    & 81.0 & 42.0 & 81.3 & 50.0 \\
        50    & 82.4 & 46.0 & 81.7 & 71.0 \\
        100   & 84.0 & 50.0 & 83.3 & 81.0 \\
        200   & 84.0 & 54.0 & 83.6 & 88.0 \\
        1,000 & 84.5 & 84.0 & 84.2 & 96.0 \\
        2,000 & 84.4 & 92.0 & 84.0 & 98.0 \\
        4,000 & 84.6 & 96.0 & 83.7 & 99.0 \\
        \bottomrule
    \end{tabularx}
    \caption{Results of the $l1$ regularization on binary part models, regarding the sparsity of activation on CUB. Using the \% of 0 column, we can deduce the percentage of 1}
    \label{tab:binary_l1impact}
\end{table}

\begin{table}[H]
    \centering
    \footnotesize
    \setlength{\tabcolsep}{2.5pt}
    \begin{tabularx}{\columnwidth}{@{} X *{6}{c} @{}}
        \toprule
        & \multicolumn{3}{c}{\textbf{Ternary}} & \multicolumn{3}{c}{\textbf{Ternary+$l1$}} \\
        \cmidrule(lr){2-4} \cmidrule(lr){5-7}
        \textbf{\# of Parts} & \textbf{Acc.} & \textbf{\% of 0} & \textbf{\% of 1} & \textbf{Acc.} & \textbf{\% of 0} & \textbf{\% of 1} \\
        \midrule
        \multicolumn{7}{c}{\textbf{Dense parts}} \\
        \midrule
        20    & 81.7 & 07.2 & 43.0 & 82.9 & 27.0 & 33.0 \\
        50    & 83.5 & 13.0 & 37.0 & 83.2 & 42.0 & 24.0 \\
        100   & 83.2 & 24.0 & 30.0 & 83.7 & 60.0 & 20.0 \\
        200   & 83.8 & 29.0 & 25.0 & 84.0 & 68.0 & 16.0 \\
        1,000 & 82.3 & 31.0 & 24.0 & 84.1 & 75.0 & 10.0 \\
        2,000 & 81.9 & 31.0 & 24.0 & 84.6 & 83.0 & 08.1 \\ 
        4,000 & 81.6 & 32.0 & 24.0 & 84.6 & 81.0 & 07.5 \\
        \midrule
        \multicolumn{7}{c}{\textbf{Regional parts}} \\
        \midrule
        20    & 81.4 & 07.9 & 41.0 & 81.0 & 37.0 & 31.0 \\
        50    & 83.0 & 12.0 & 37.0 & 81.6 & 65.0 & 20.0 \\
        100   & 84.3 & 19.0 & 32.0 & 82.7 & 73.0 & 15.0 \\
        200   & 83.6 & 29.0 & 27.0 & 84.1 & 81.0 & 12.0 \\
        1,000 & 85.2 & 75.0 & 10.0 & 85.1 & 89.0 & 04.4 \\
        2,000 & 84.8 & 87.0 & 05.7 & 84.3 & 94.0 & 02.5 \\
        4,000 & 85.1 & 93.0 & 03.4 & 84.6 & 97.0 & 01.4 \\
        \bottomrule
    \end{tabularx}
    \caption{Results of the $l1$ regularization on ternary part models, regarding the sparsity of activation on CUB. Using the \% of 0 and \% of 1 columns, we can deduce the percentage of -1}
    \label{tab:ternary_l1impact}
\end{table}

\section{Visualizations}

\subsection{Binary/Ternary visualizations}

\begin{figure*}[ht]
    \centering
    \includegraphics[height=0.96\textheight, keepaspectratio]{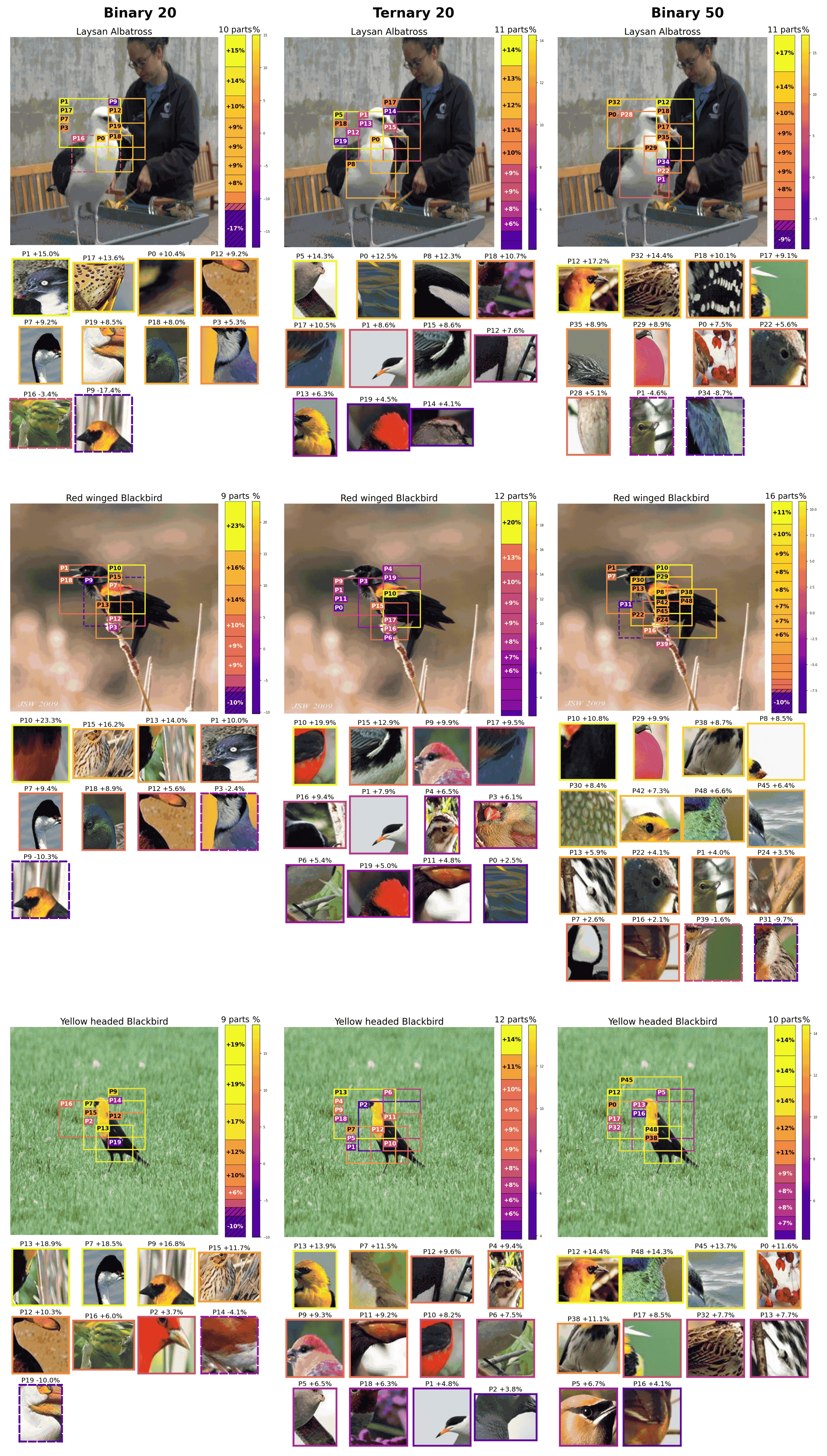}
    \caption{Examples of decisions of the binary/ternary models with 20 parts and of the binary model with 50 parts.}
    \label{fig:planche_1}
\end{figure*}

\begin{figure*}[ht]
    \centering
    \includegraphics[height=0.96\textheight, keepaspectratio]{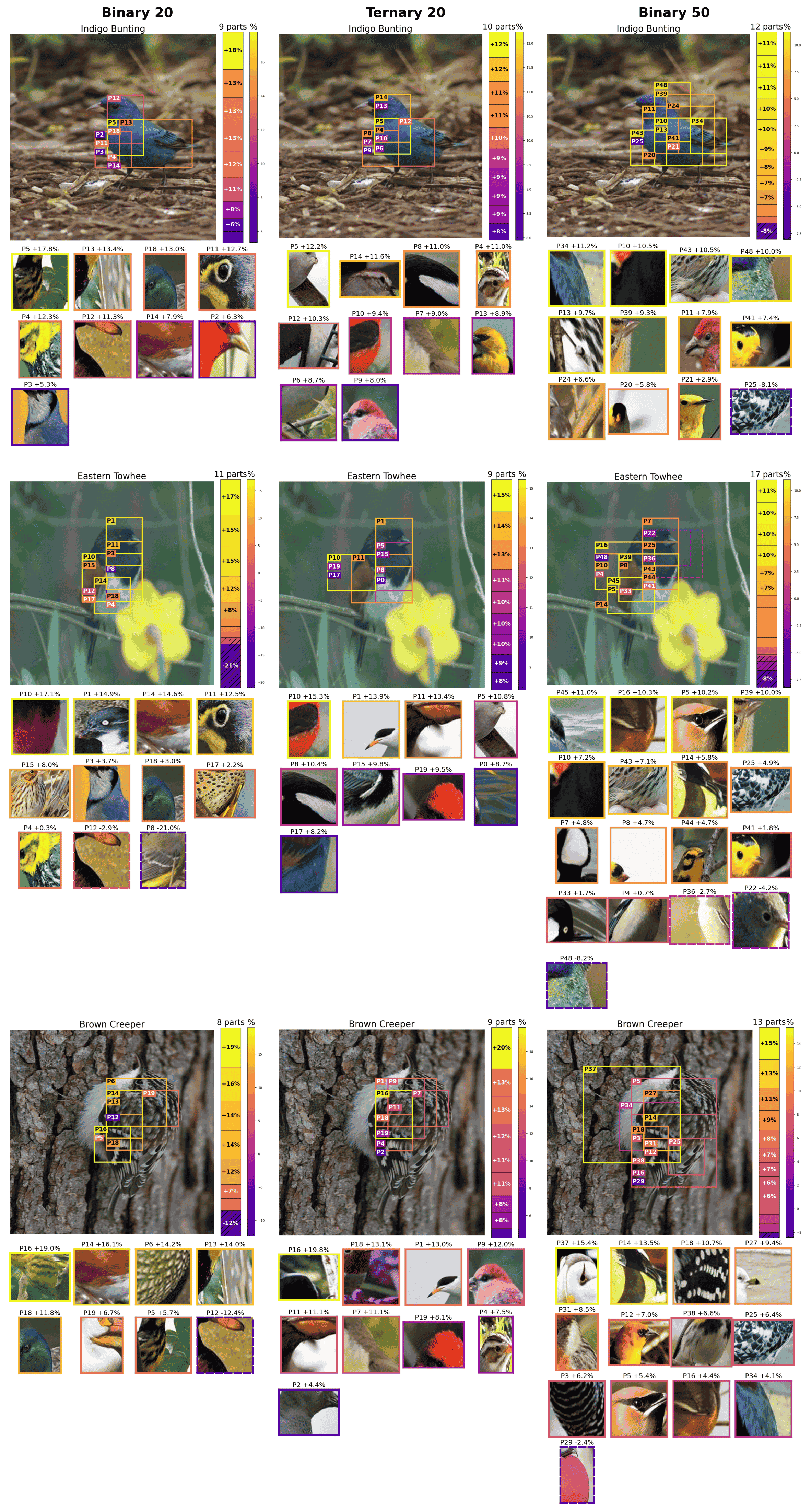}
    \caption{More examples of decisions of the binary/ternary models with 20 parts and of the binary model with 50 parts.\ }
    \label{fig:planche_2}
\end{figure*}

Several visualizations of decisions are provided for three regional part models: binary/ternary with 20 parts and binary with 50 parts, see \autoref{fig:planche_1} and \autoref{fig:planche_2}. The visualization shows all the activated parts on the image, the corresponding part prototypes and their percentage participation in the decision.
Interestingly, the ternary model relies less on negative evidence to classify than the binary model on these examples.
Moreover, the model with more parts uses more information spread over the image.

\subsection{Part visualization and their classes}

\begin{figure*}[ht]
    \centering
    \includegraphics[width=\textwidth]{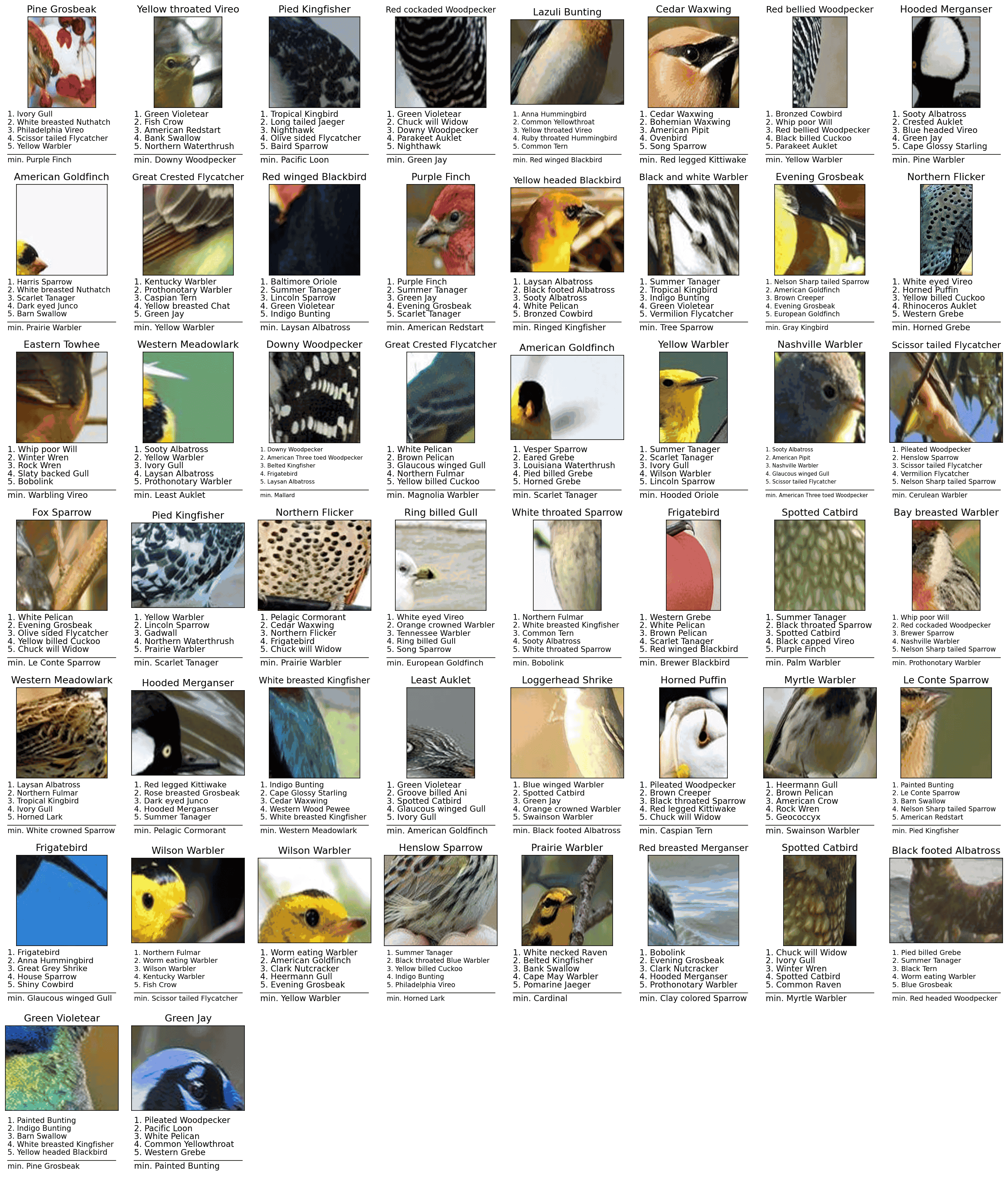}
    \caption{Parts of the binary regional model with 50 parts, with the five most and the least influenced classes.}
    \label{fig:part_to_class_50}
\end{figure*}

The next \autoref{fig:part_to_class_50} shows the 50 parts of the binary regional part model. We also write the five classes that rely the most on each part and the category that is the most negatively influenced. These categories are the ones with the highest, respectively lowest, weight in the final classification layer.

\subsection{From classes to parts}

\begin{figure*}[ht]
    \centering
    \includegraphics[width=.96\textwidth]{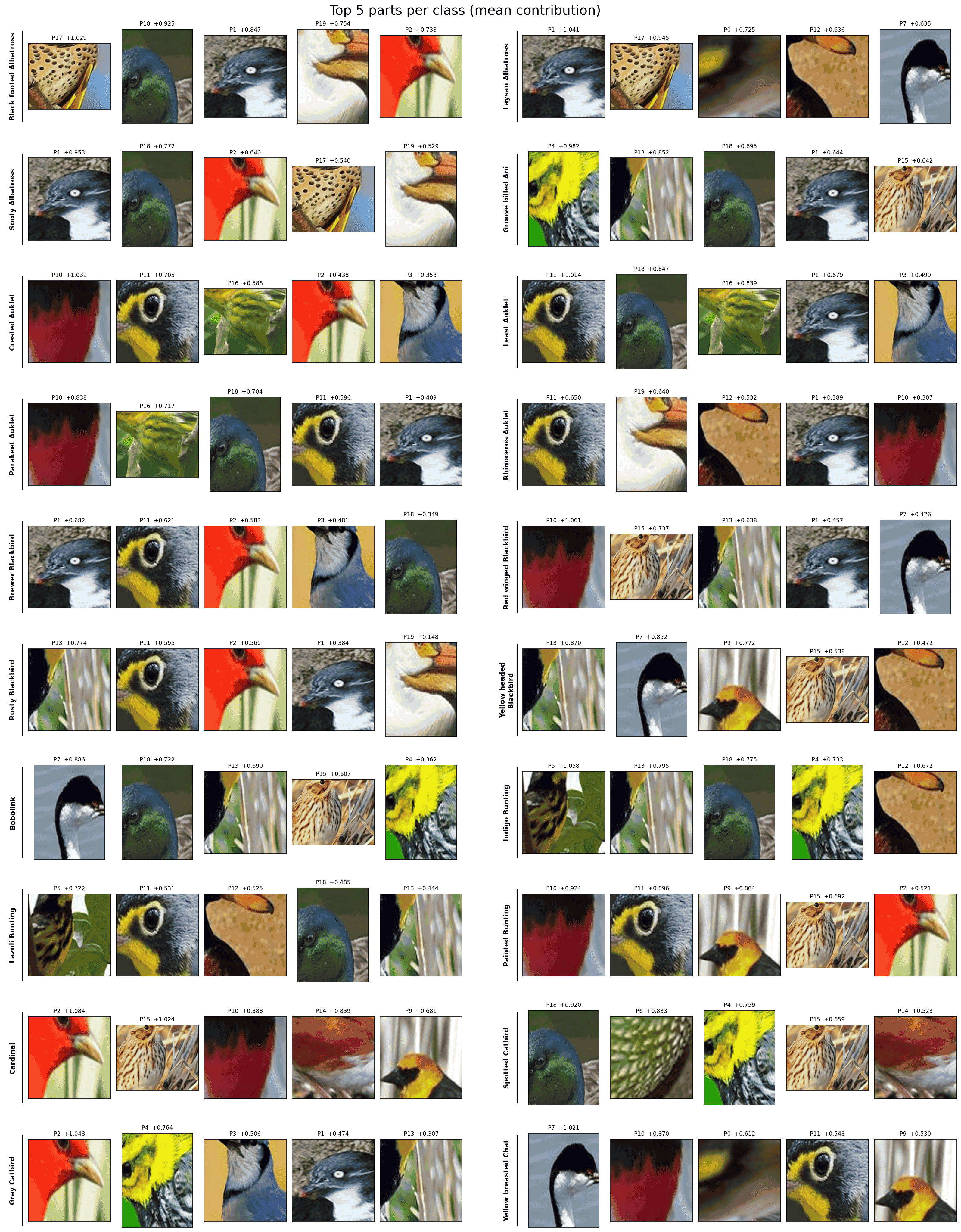}
    \caption{Classes to parts visualization for the binary regional parts model with 20 parts.}
    \label{fig:class_to_part}
\end{figure*}

\begin{figure*}[ht]
    \centering
    \includegraphics[width=.96\textwidth]{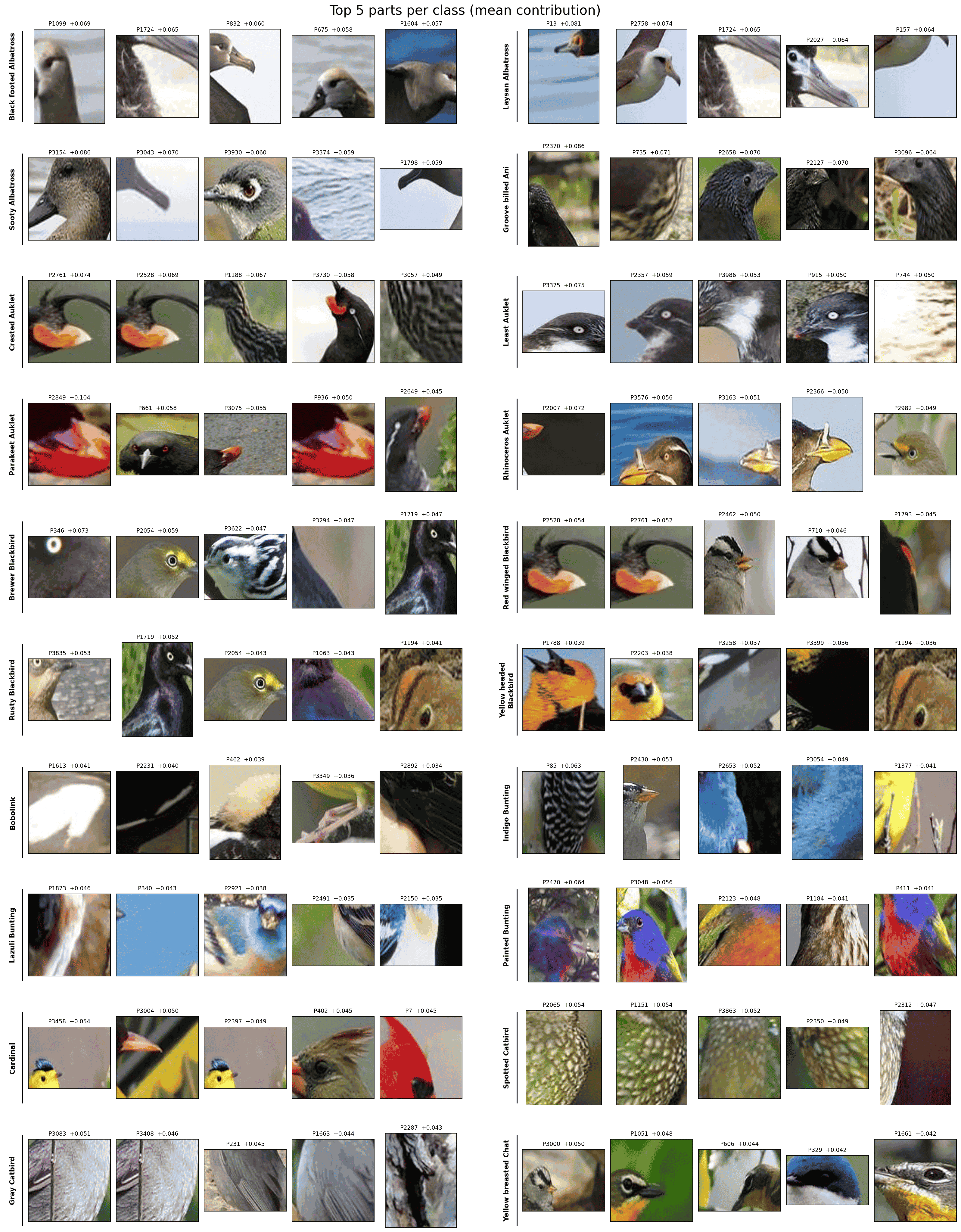}
    \caption{Classes to parts visualization for the Base regional parts model with 4,000 parts.}
    \label{fig:class_to_part_base}
\end{figure*}

\begin{figure*}[ht]
    \centering
    \includegraphics[width=0.96\textwidth]{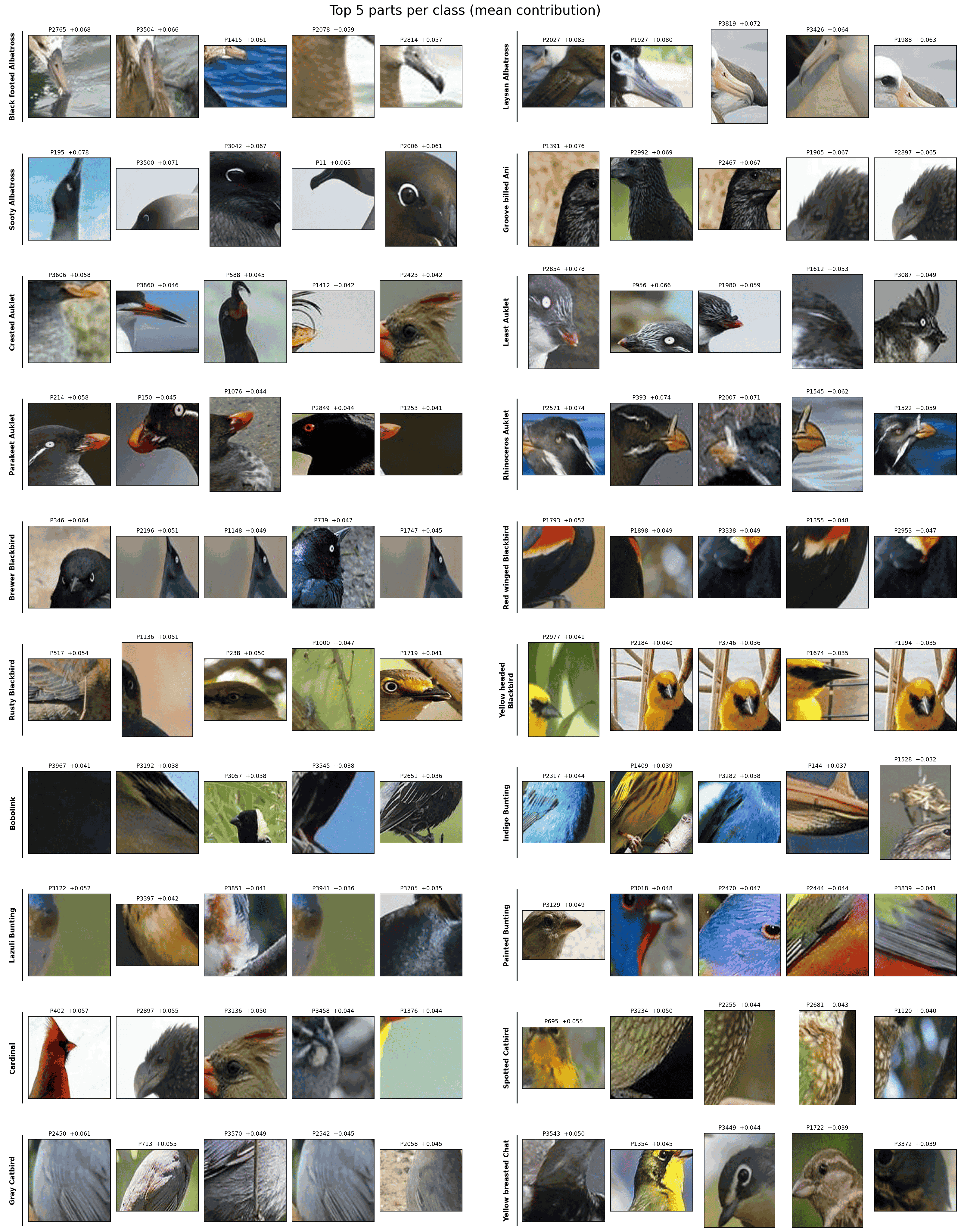}
    \caption{Classes to parts visualization for the ASSIGN regional parts model with 4,000 parts.}
    \label{fig:class_to_part_assign}
\end{figure*}

We further visualize the top five parts for a set of given categories, with three different models, see \autoref{fig:class_to_part}, \autoref{fig:class_to_part_base}, and \autoref{fig:class_to_part_assign}.
The first \autoref{fig:class_to_part} shows the parts of a model of 20 parts. Thus, the same parts occur in multiple categories and parts are very diverse.
The two following models in \autoref{fig:class_to_part_base} and \autoref{fig:class_to_part_assign} have 4,000 parts and it is therefore easier to understand the class, since parts are more specific to the category. However, we note that some parts are highly similar and share the same or similar prototypes.

\subsection{Saliency maps}

\begin{figure*}[p]
    \centering
    \begin{minipage}[b]{0.47\textwidth}
        \centering
        \begin{subfigure}{\textwidth}
            \centering
            \includegraphics[height=.96\textheight, width=\textwidth, keepaspectratio]{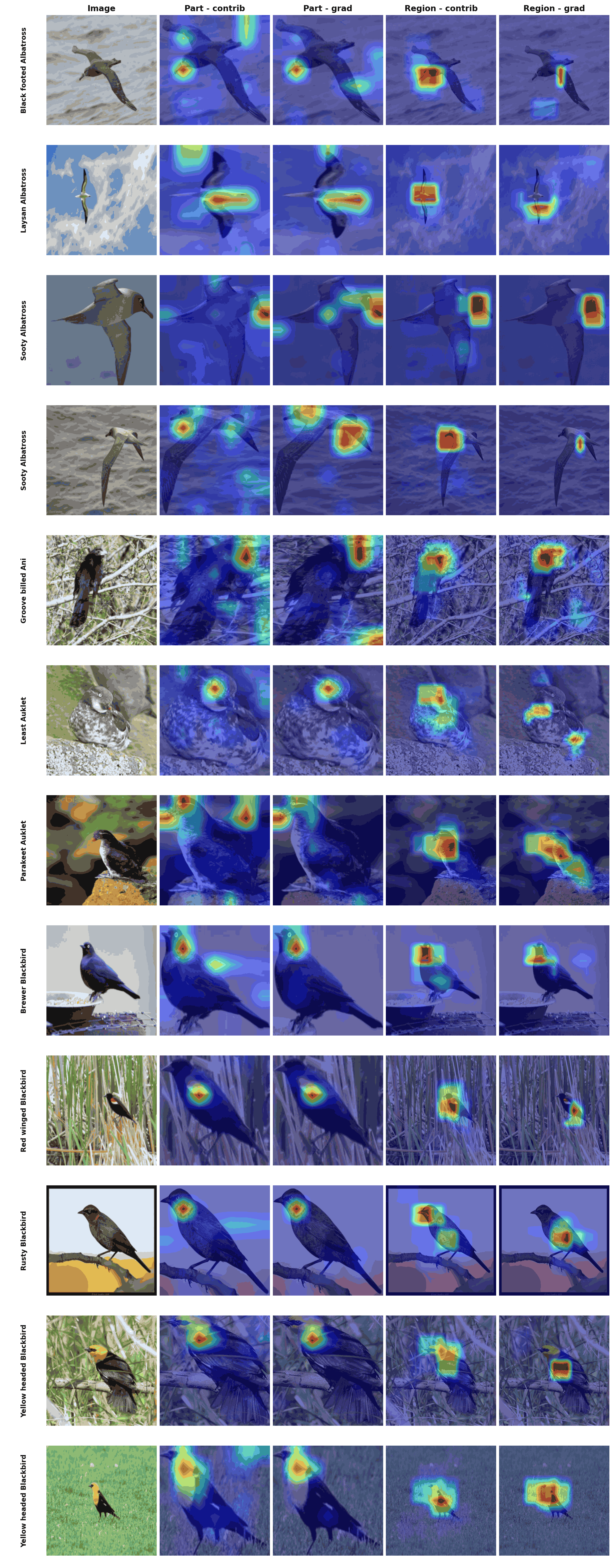}
            \label{fig:saliency_map_1}
        \end{subfigure}
        
    \end{minipage}%
    \hfill%
    \begin{minipage}[b]{0.47\textwidth}
        \centering
        \begin{subfigure}{\textwidth}
            \centering
            \includegraphics[height=.96\textheight, width=\textwidth, keepaspectratio]{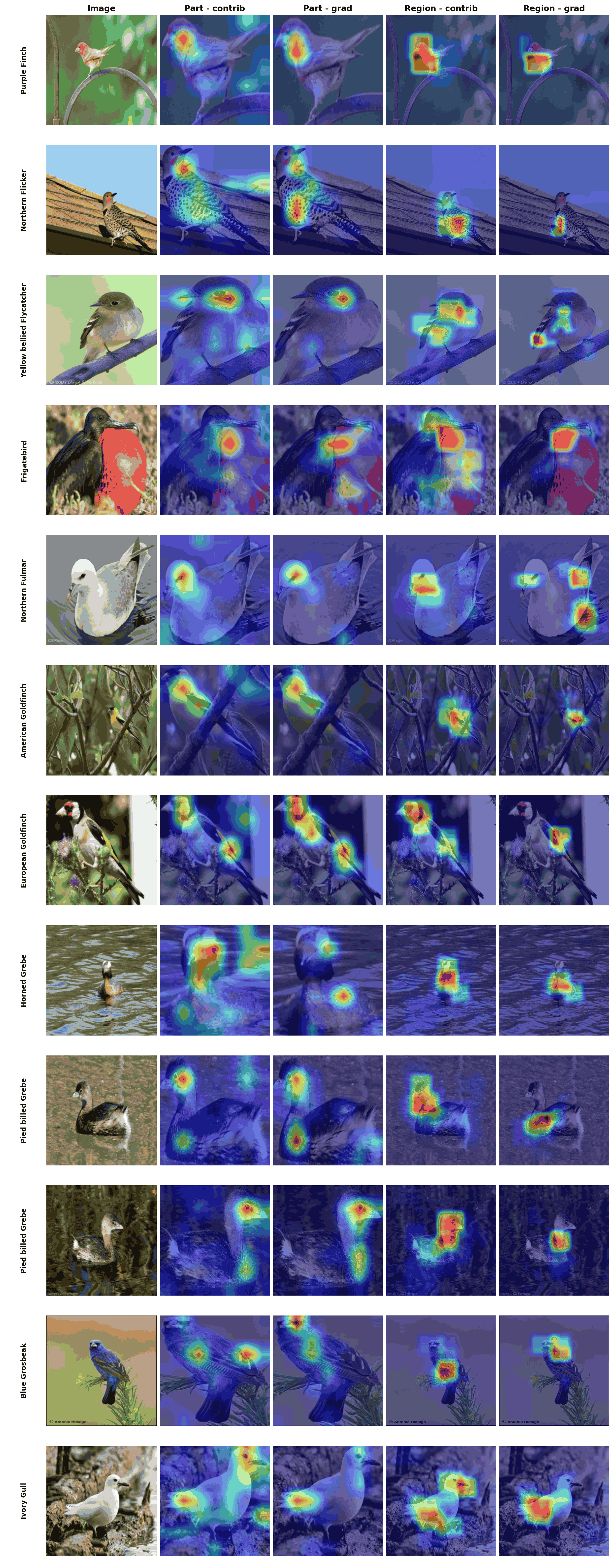}
            \label{fig:saliency_map_2}
        \end{subfigure}
        
    \end{minipage}
            \caption{Saliency maps with contribution and gradient for the dense and regional part models.}

            \label{fig:saliency_map_suppl_2}

\end{figure*}

Next, we show our proposed contribution and gradient saliency maps that highlight important regions for a decision, see \autoref{fig:saliency_map_suppl_2}.
We note that the images for the dense parts correspond to cropped images of the dataset and that we keep uncropped images for regional parts.
We see that all saliency maps focus on sparse regions. Moreover, we observe that the gradient visualization for the regional model focuses on fewer and smaller regions than contribution in general.

\subsection{Part-class assignment}
\begin{figure*}[!tp]
    \centering
    \begin{minipage}[b]{0.48\textwidth}
        \centering
        \begin{subfigure}{\textwidth}
            \centering
            \includegraphics[height=0.21\textheight, width=\textwidth, keepaspectratio]{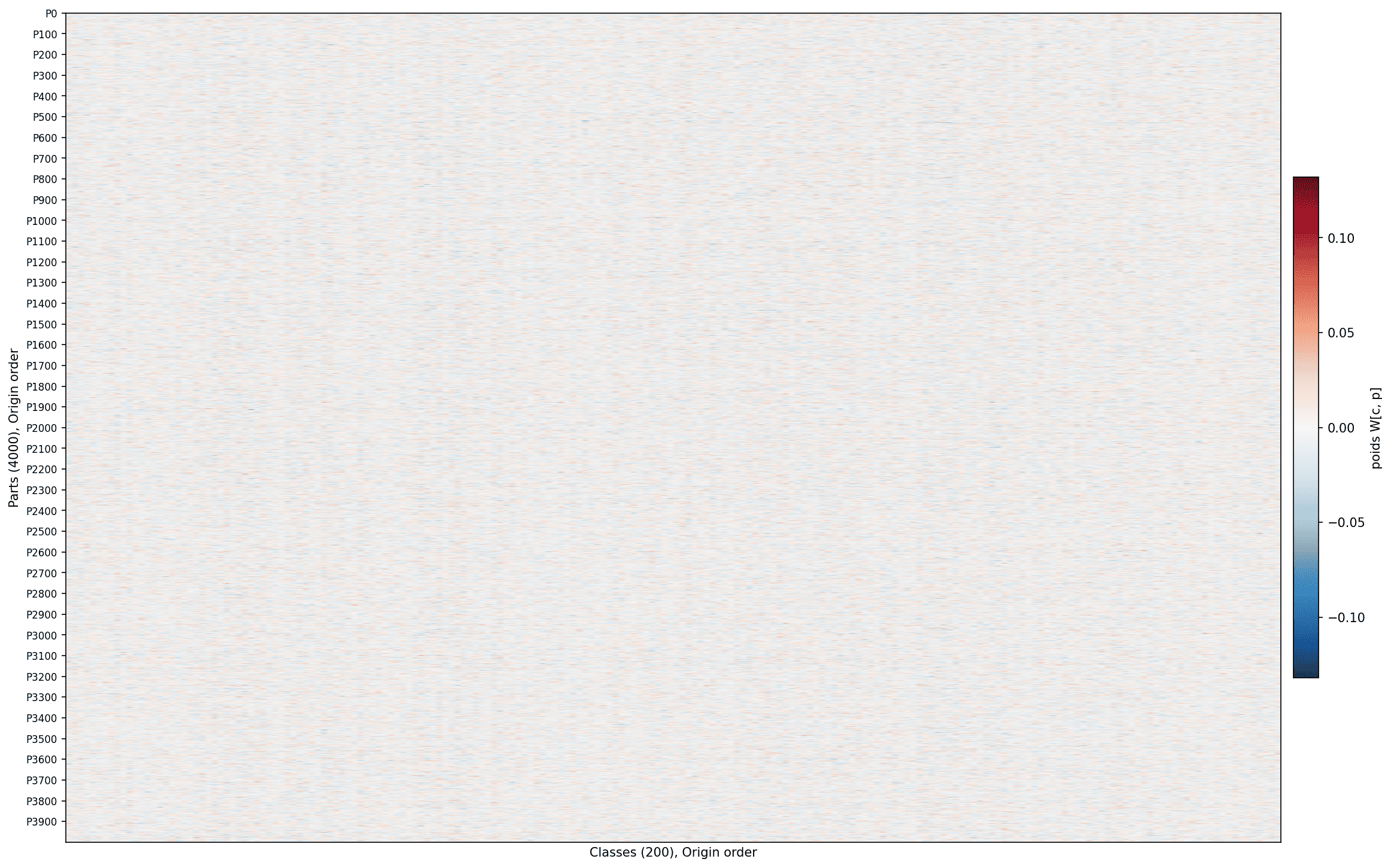}
            \caption{Dense Base model (4000 parts)}
            \label{fig:heatmap_dense_base}
        \end{subfigure}
        
        \vspace{0.2cm}
        
        \begin{subfigure}{\textwidth}
            \centering
            \includegraphics[height=0.21\textheight, width=\textwidth, keepaspectratio]{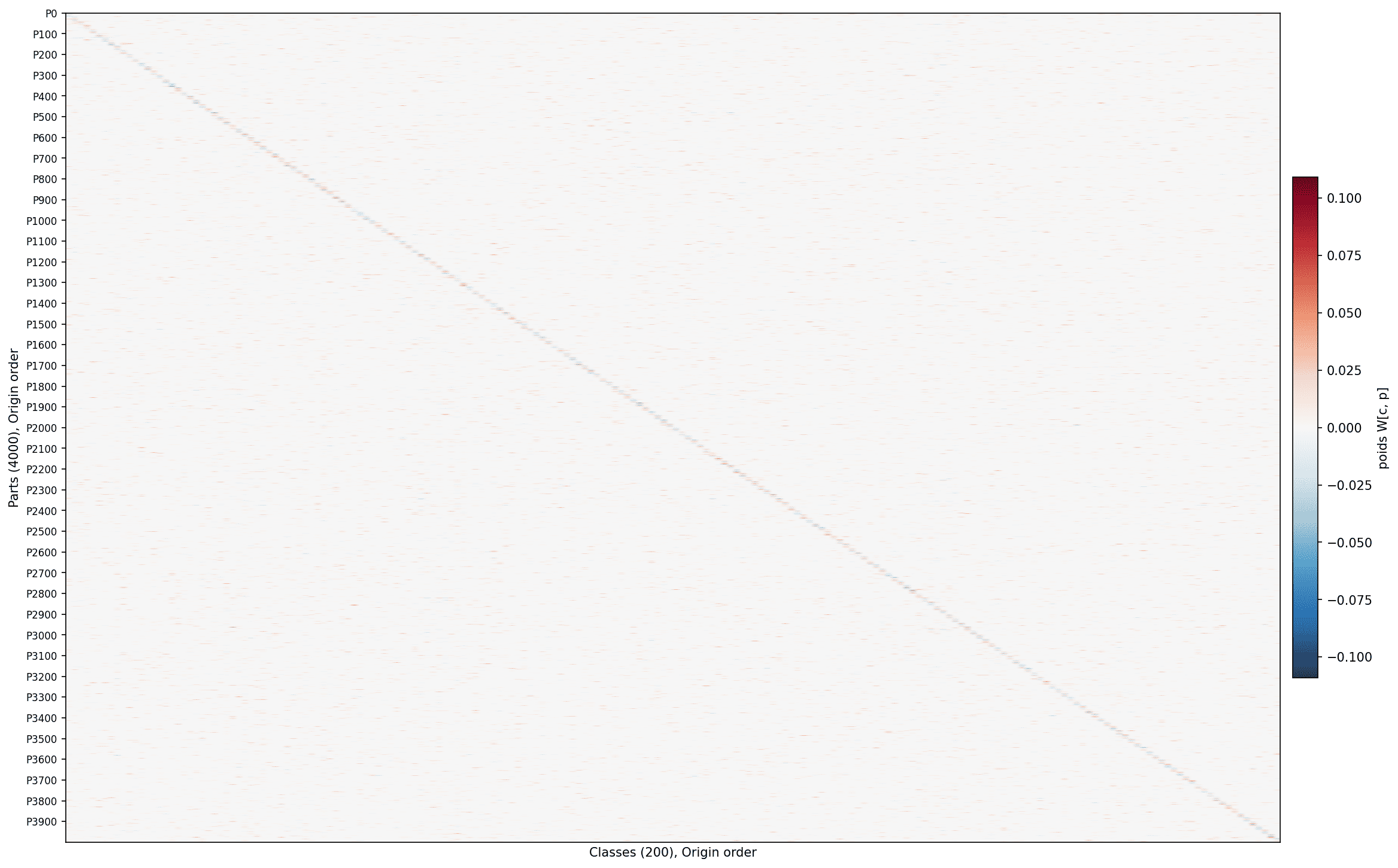}
            \caption{Dense CS model (4000 parts)}
            \label{fig:heatmap_dense_CS}
        \end{subfigure}

        \vspace{0.2cm}

        \begin{subfigure}{\textwidth}
            \centering
            \includegraphics[height=0.21\textheight, width=\textwidth, keepaspectratio]{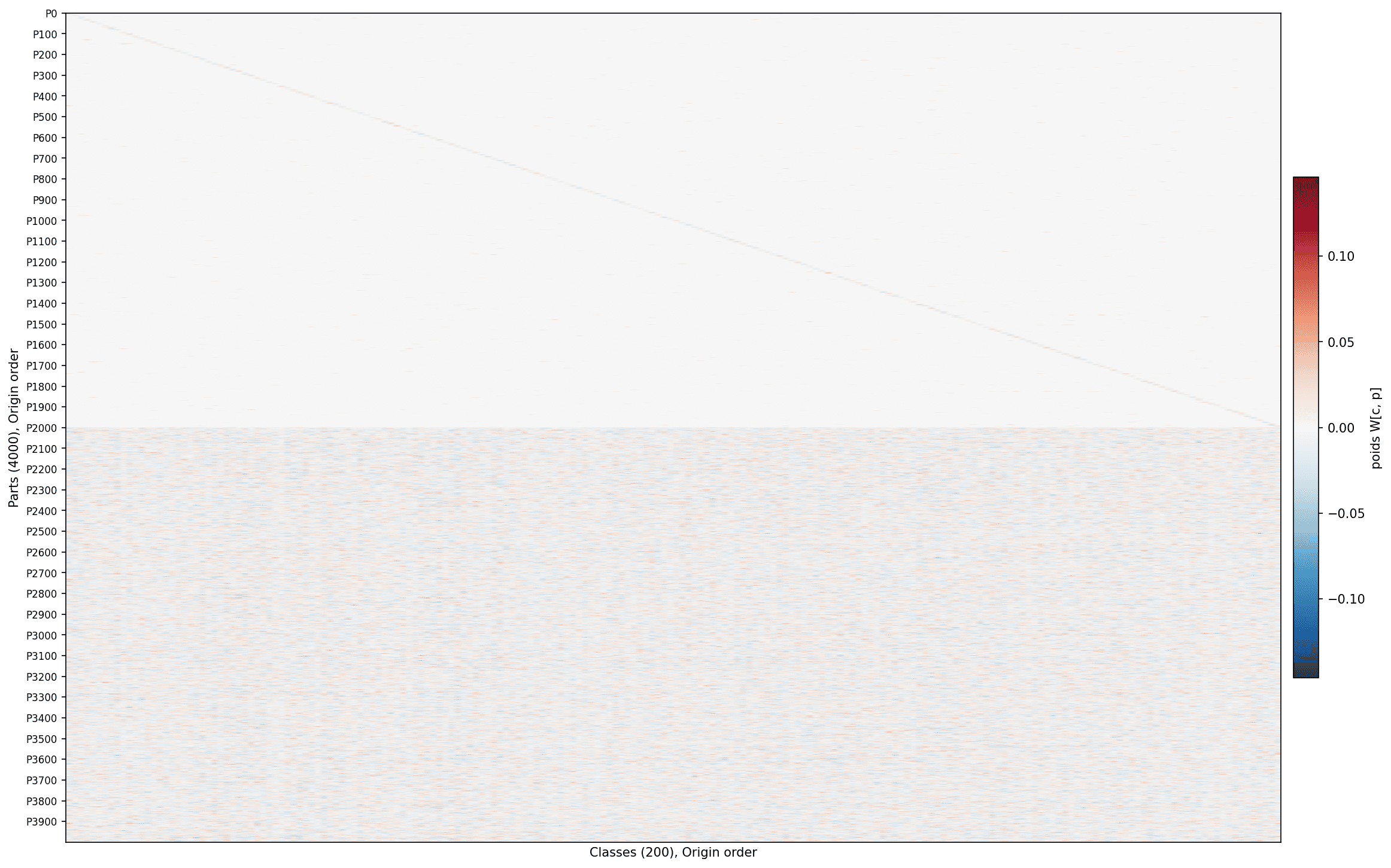}
            \caption{Dense CS hybrid model (4000 parts)}
            \label{fig:heatmap_dense_CSH}
        \end{subfigure}
        
        \caption{Dense part models with various regularizations}
        \label{fig:heatmap_dense}
    \end{minipage}%
    \hfill%
    \begin{minipage}[b]{0.48\textwidth}
        \centering
        \begin{subfigure}{\textwidth}
            \centering
            \includegraphics[height=0.21\textheight, width=\textwidth, keepaspectratio]{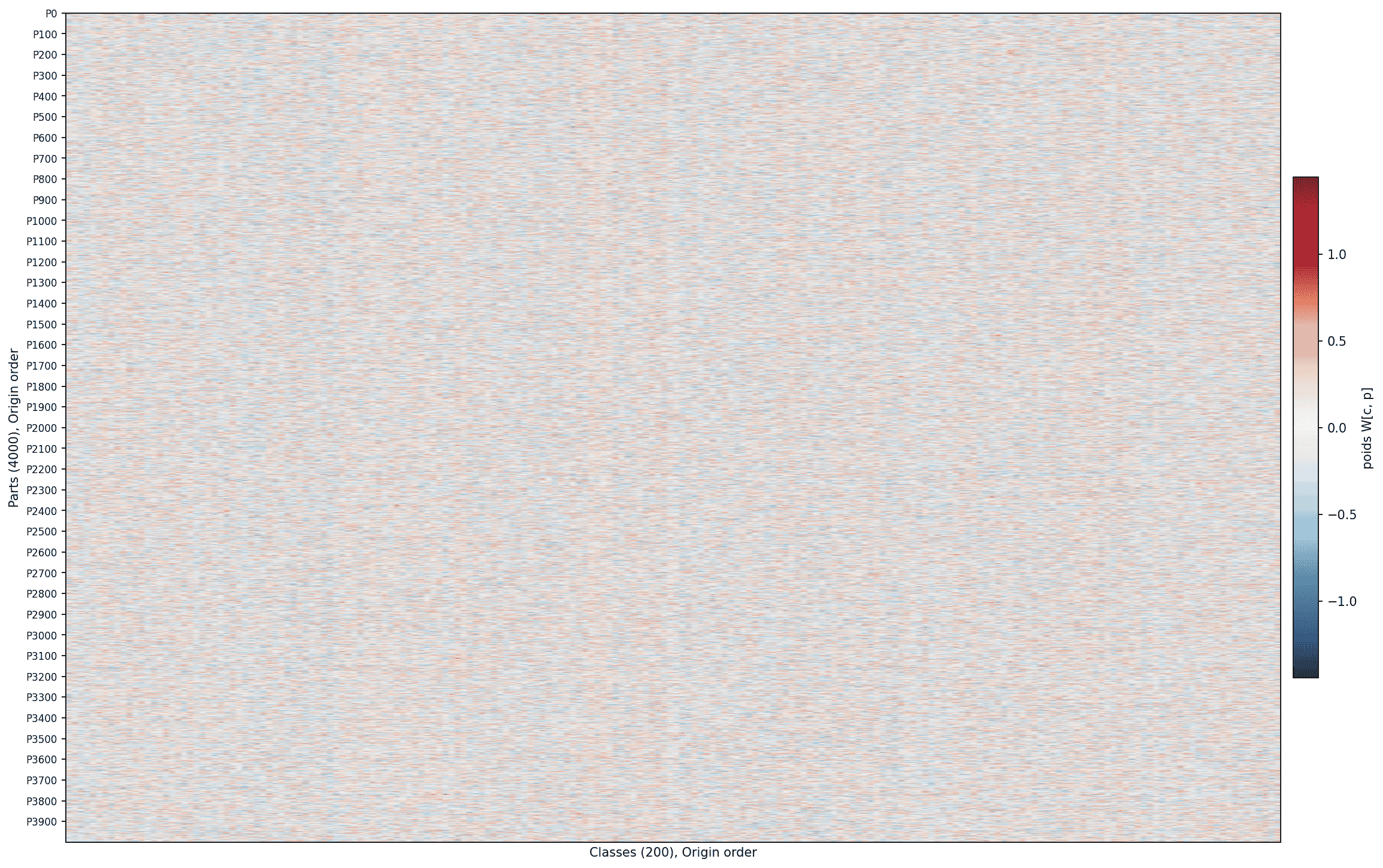}
            \caption{Regional Base model (4000 parts)}
            \label{fig:heatmap_region_base}
        \end{subfigure}
        
        \vspace{0.2cm}
        
        \begin{subfigure}{\textwidth}
            \centering
            \includegraphics[height=0.21\textheight, width=\textwidth, keepaspectratio]{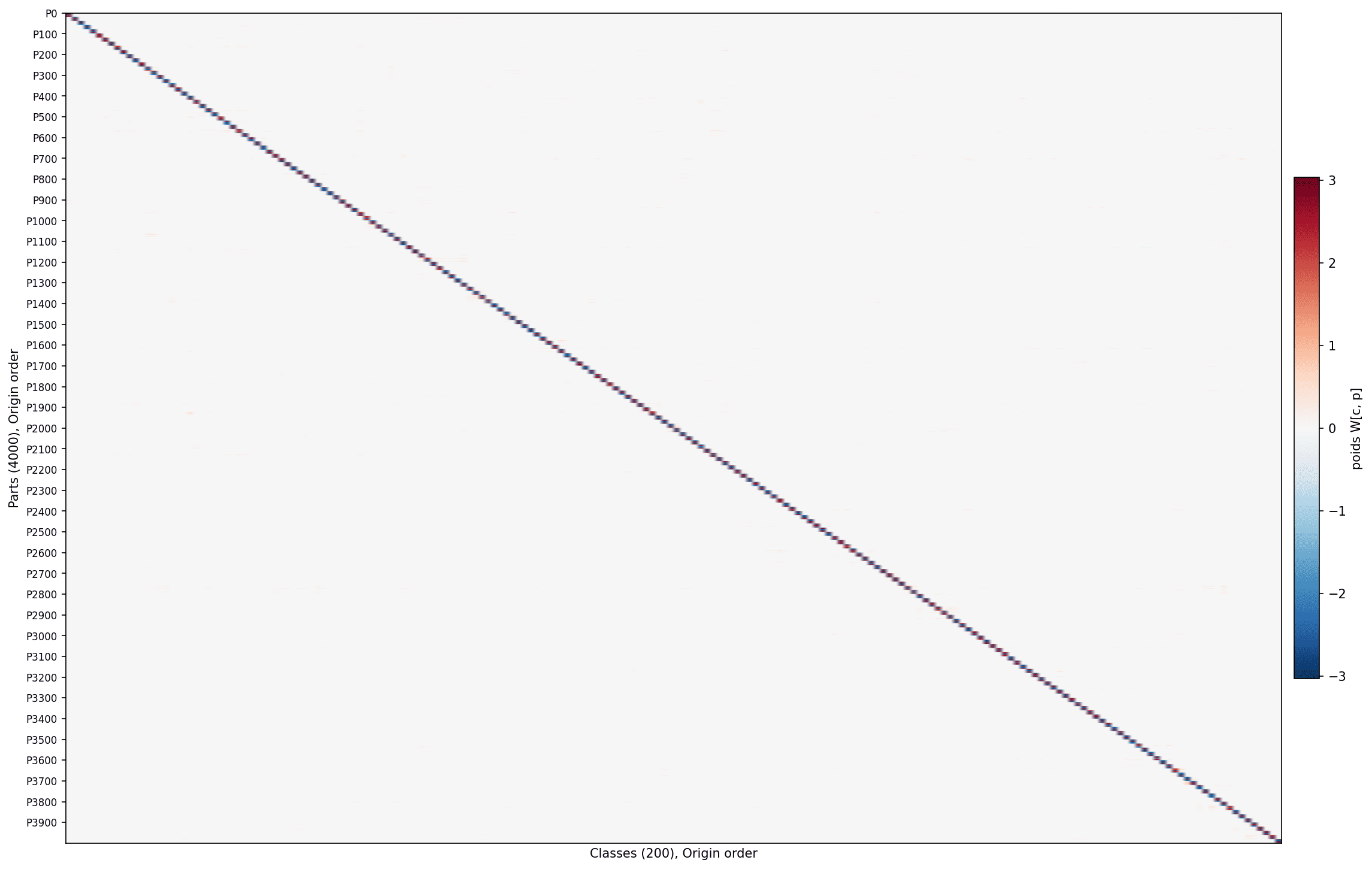}
            \caption{Regional CS model (4000 parts)}
            \label{fig:heatmap_region_CS}
        \end{subfigure}

        \vspace{0.2cm}

        \begin{subfigure}{\textwidth}
            \centering
            \includegraphics[height=0.21\textheight, width=\textwidth, keepaspectratio]{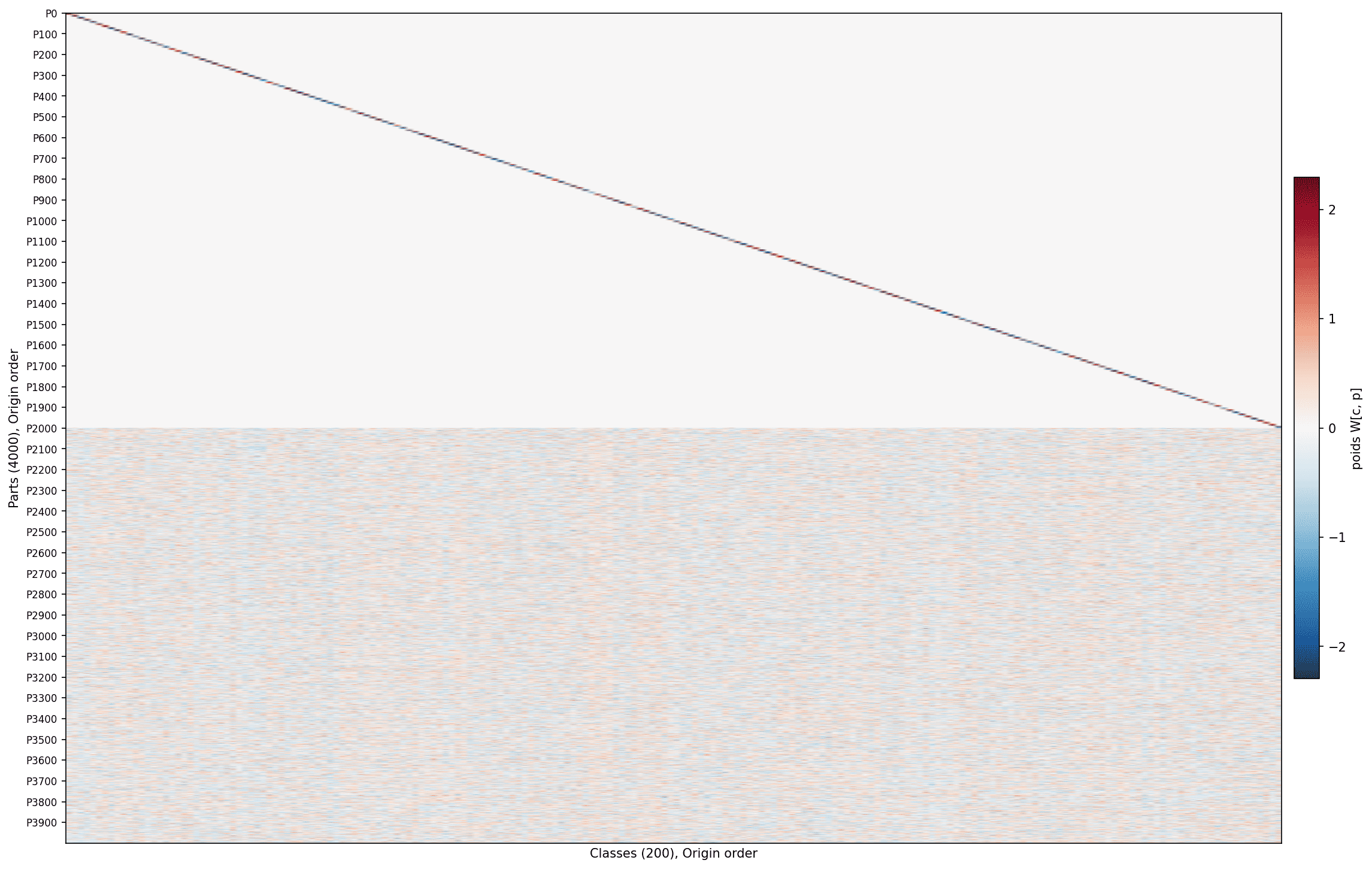}
            \caption{Regional CS hybrid model (4000 parts)}
            \label{fig:heatmap_region_CSH}
        \end{subfigure}
        
        \caption{Regional part models with various regularizations}
        \label{fig:heatmap_region}
    \end{minipage}
\end{figure*}

\begin{figure*}[!tp]
    \centering
    \begin{minipage}[b]{0.48\textwidth}
        \centering
        \begin{subfigure}{\textwidth}
            \centering
            \includegraphics[height=0.21\textheight, width=\textwidth, keepaspectratio]{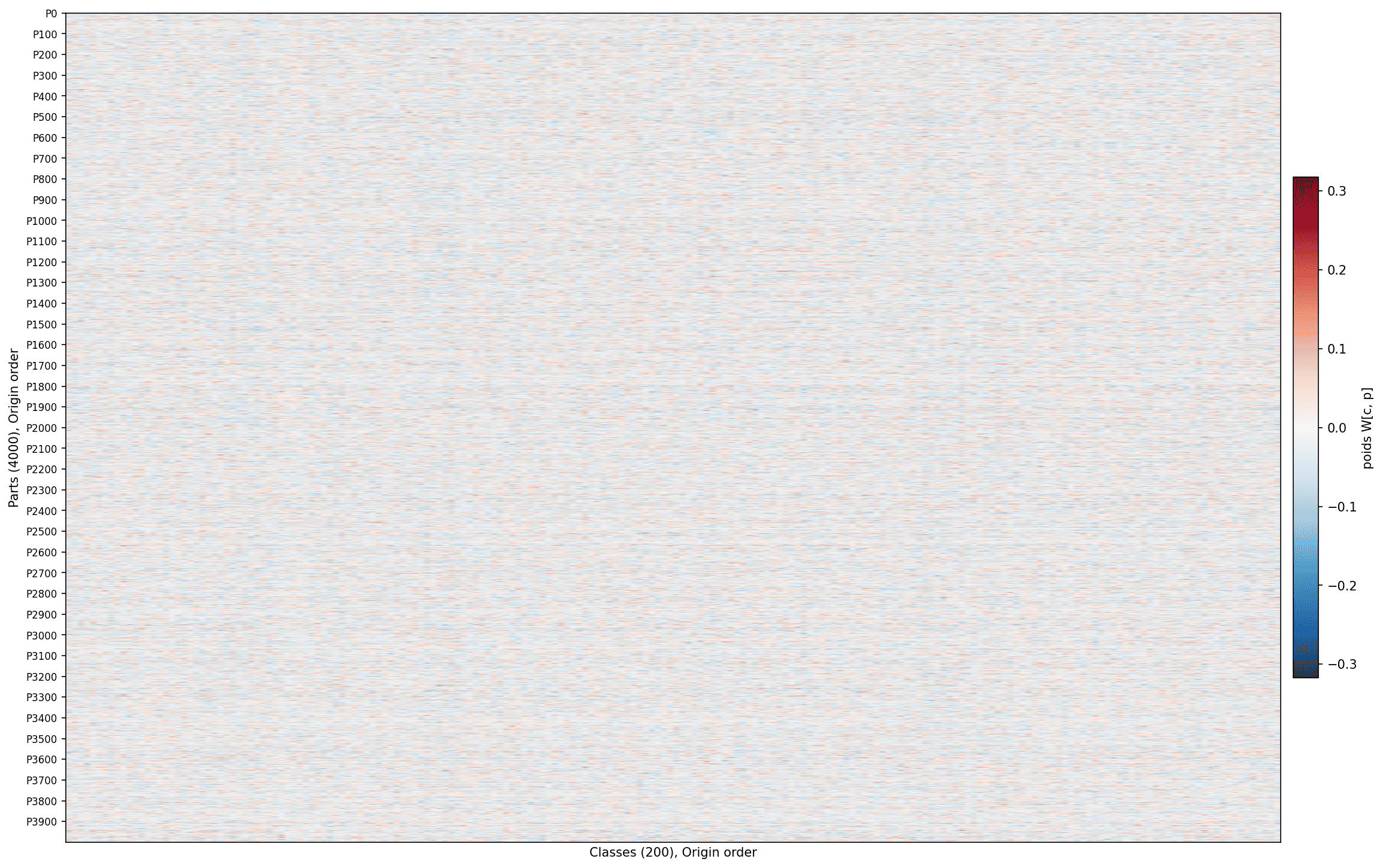}
            \caption{Dense Ortho model (4000 parts)}
            \label{fig:heatmap_dense_ortho}
        \end{subfigure}
        
        \vspace{0.2cm}
        
        \begin{subfigure}{\textwidth}
            \centering
            \includegraphics[height=0.21\textheight, width=\textwidth, keepaspectratio]{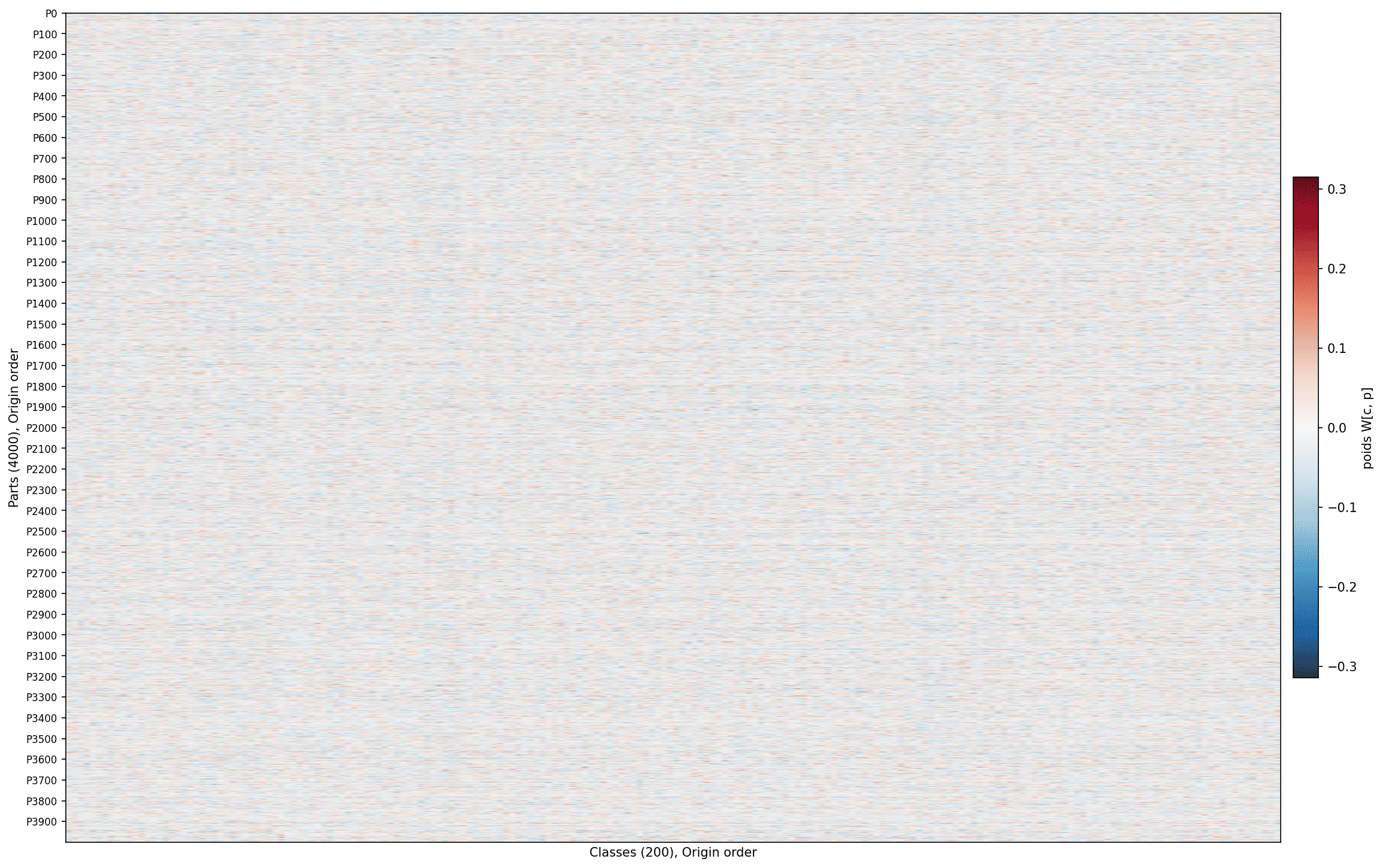}
            \caption{Dense Assign model (4000 parts)}
            \label{fig:heatmap_dense_ASSIGN}
        \end{subfigure}

        \vspace{0.2cm}

        \begin{subfigure}{\textwidth}
            \centering
            \includegraphics[height=0.21\textheight, width=\textwidth, keepaspectratio]{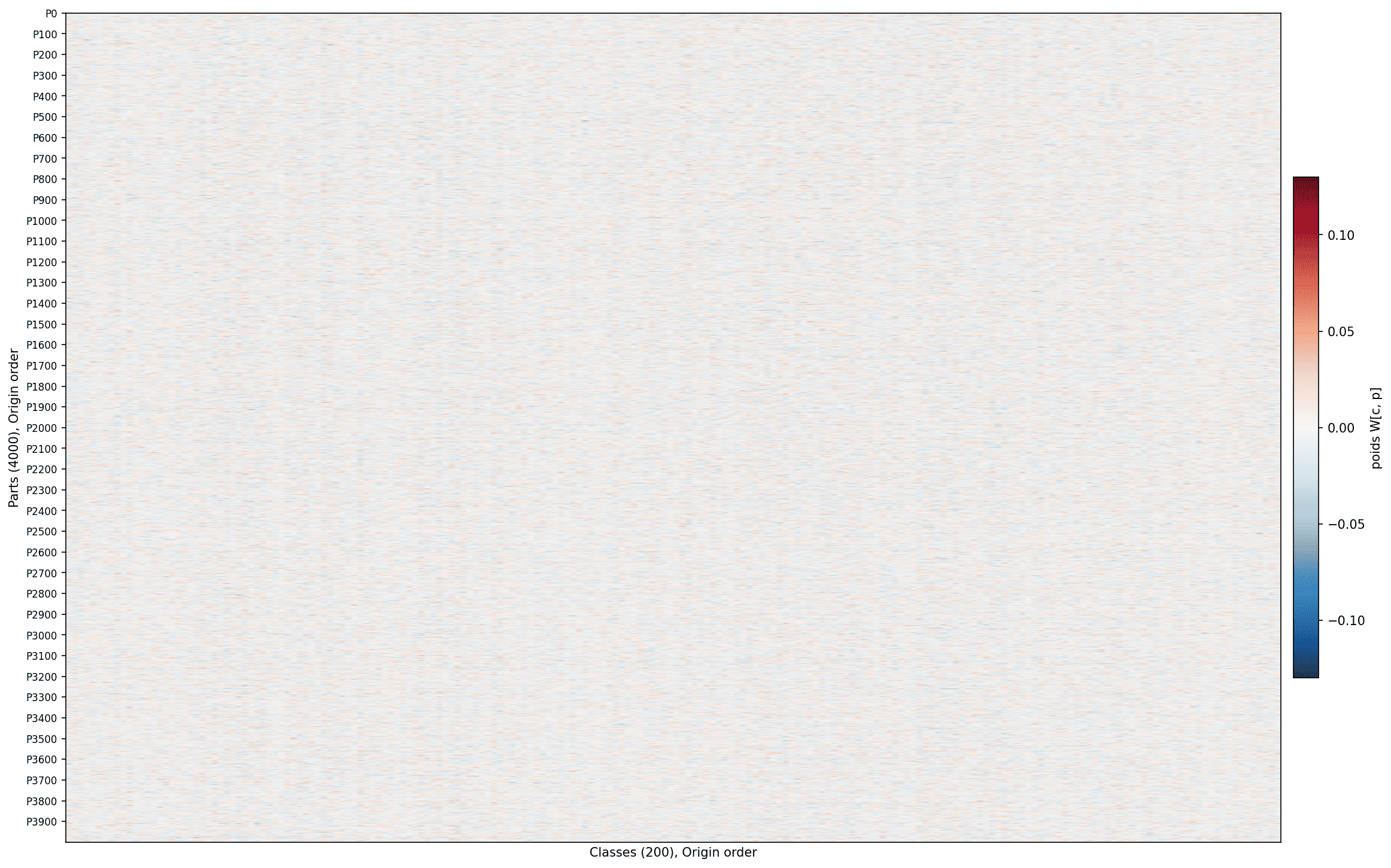}
            \caption{Dense Subspaces model (4000 parts)}
            \label{fig:heatmap_dense_SUB}
        \end{subfigure}

        \vspace{0.2cm}

        \begin{subfigure}{\textwidth}
            \centering
            \includegraphics[height=0.21\textheight, width=\textwidth, keepaspectratio]{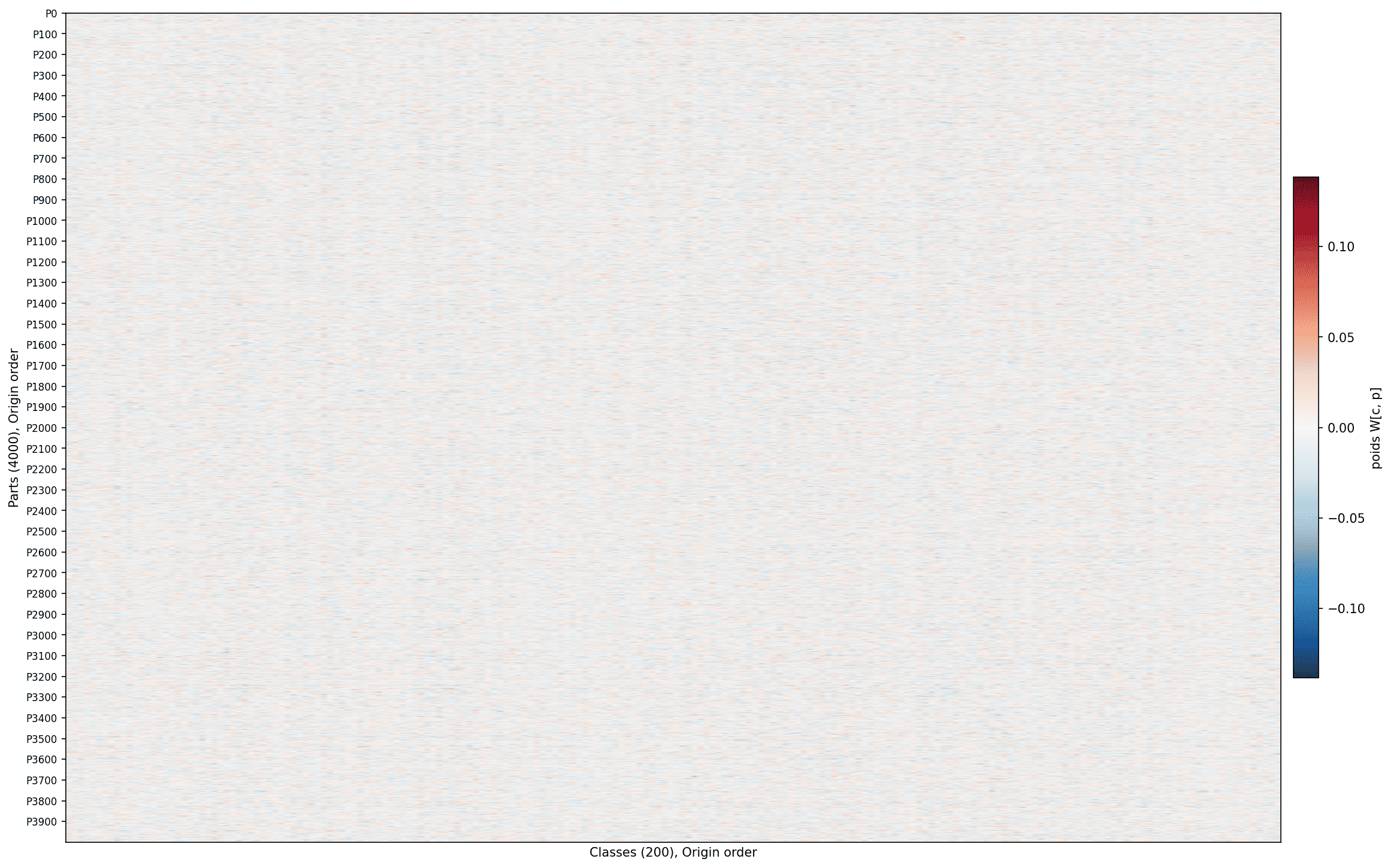}
            \caption{Dense CLSEP model (4000 parts)}
            \label{fig:heatmap_dense_CLSEP}
        \end{subfigure}
        
        \caption{Dense part models with various regularizations}
        \label{fig:heatmap_dense_other}
    \end{minipage}
    \hfill 
    \begin{minipage}[b]{0.48\textwidth}
        \begin{subfigure}{\textwidth}
            \centering
            \includegraphics[height=0.21\textheight, width=\textwidth, keepaspectratio]{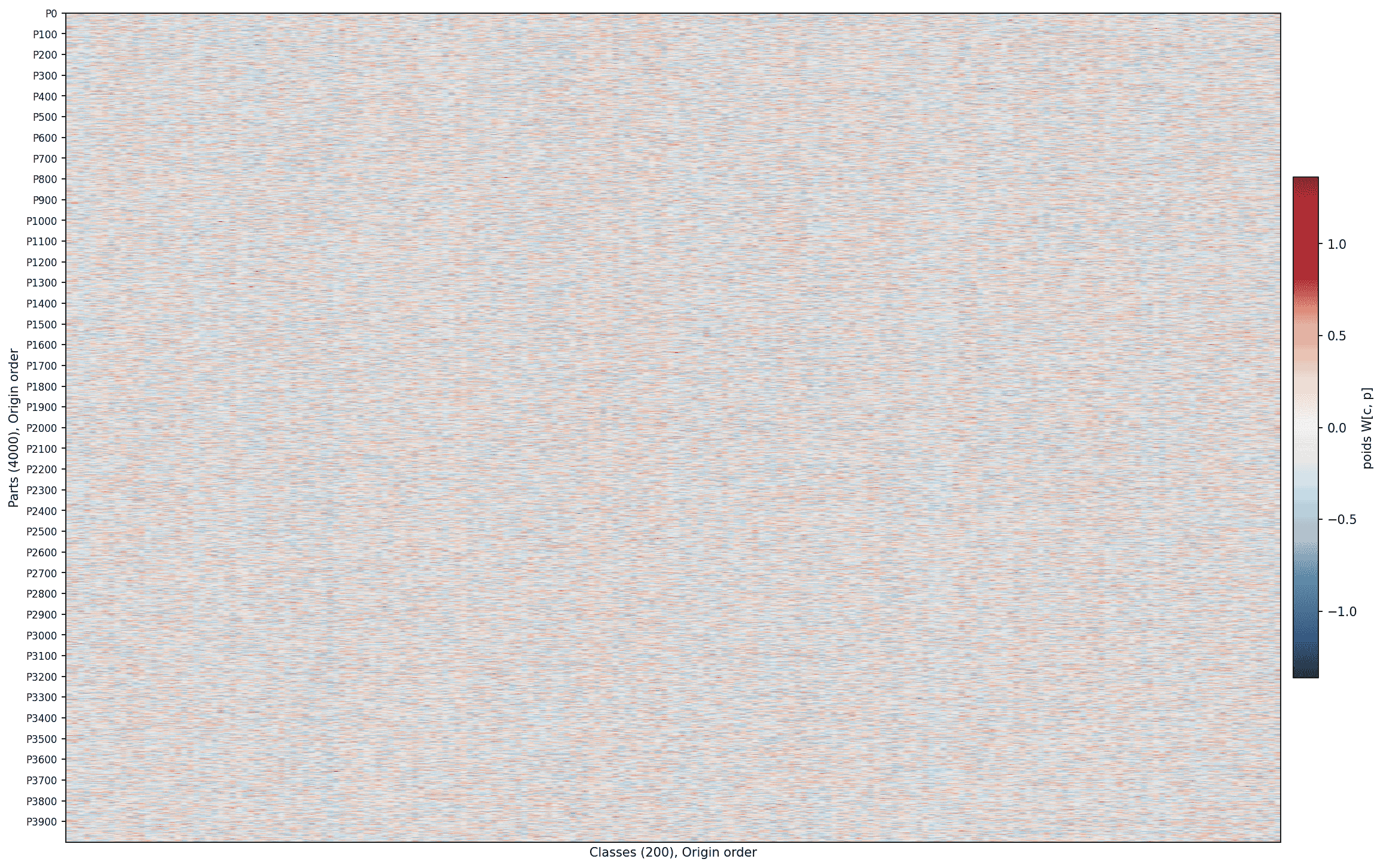}
            \caption{Regional Ortho model (4000 parts)}
            \label{fig:heatmap_region_ortho}
        \end{subfigure}
        
        \vspace{0.2cm}
        
        \begin{subfigure}{\textwidth}
            \centering
            \includegraphics[height=0.21\textheight, width=\textwidth, keepaspectratio]{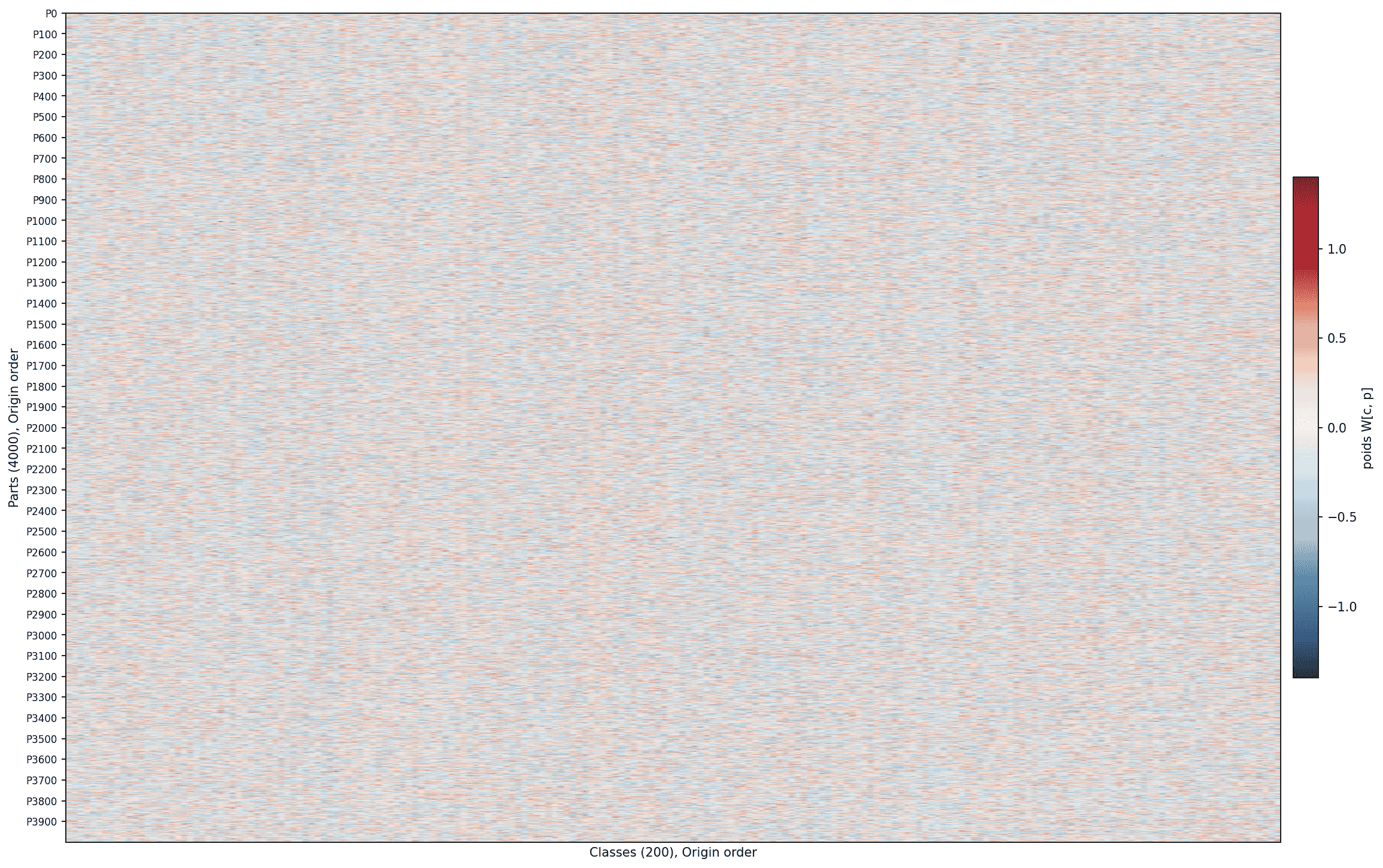}
            \caption{Regional Assign model (4000 parts)}
            \label{fig:heatmap_region_ASSIGN}
        \end{subfigure}

        \vspace{0.2cm}

        \begin{subfigure}{\textwidth}
            \centering
            \includegraphics[height=0.21\textheight, width=\textwidth, keepaspectratio]{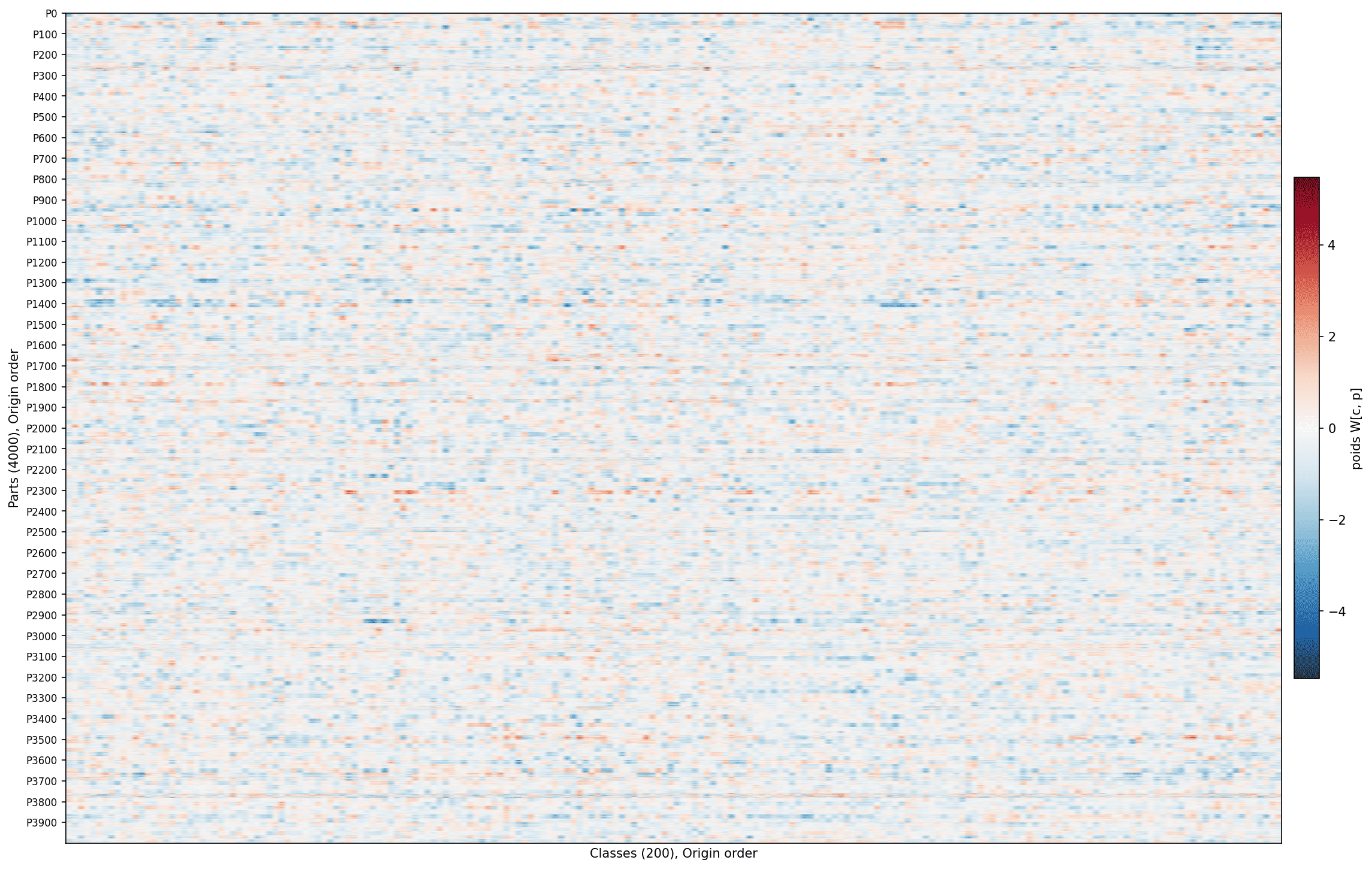}
            \caption{Regional Subspaces model (4000 parts)}
            \label{fig:heatmap_region_SUB}
        \end{subfigure}

        \vspace{0.2cm}

        \begin{subfigure}{\textwidth}
            \centering
            \includegraphics[height=0.21\textheight, width=\textwidth, keepaspectratio]{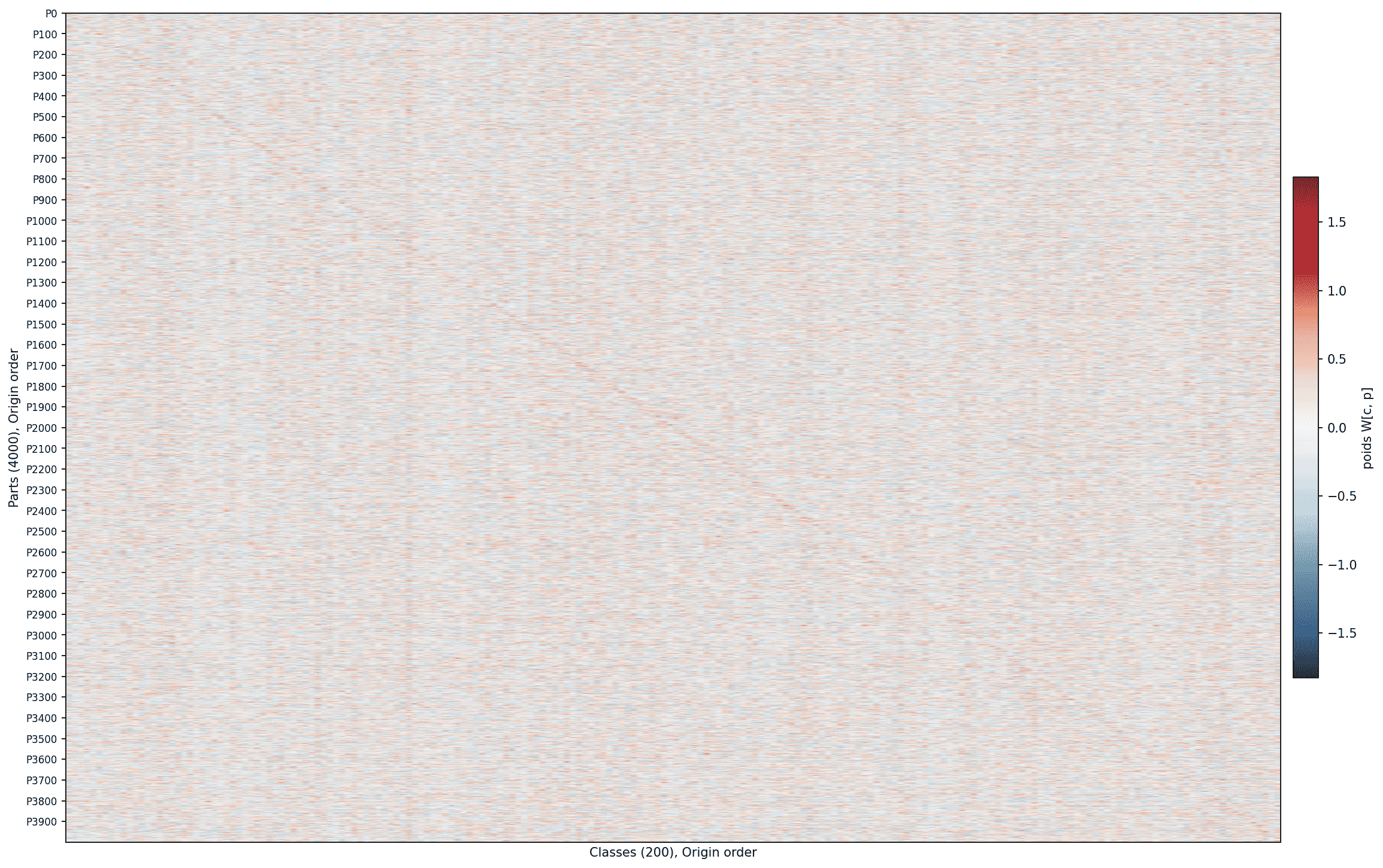}
            \caption{Regional CLSEP model (4000 parts)}
            \label{fig:heatmap_region_CLSEP}
        \end{subfigure}
        
        \caption{Regional part models with various regularizations}
        \label{fig:heatmap_region_other}
    \end{minipage}
\end{figure*}

Finally, we propose several visualizations of matrices showing relationships between parts and classes, see \autoref{fig:heatmap_dense}, \autoref{fig:heatmap_region},
\autoref{fig:heatmap_dense_other}, and
\autoref{fig:heatmap_region_other}.
The magnitude of the weights in the final layer is visualized and we can observe that values vary in a larger range in regional models than dense ones. We further see the impact of the CS and CSh regularizations for both models in \autoref{fig:heatmap_dense} and \autoref{fig:heatmap_region}. Regarding ORTHO and ASSIGN, there is not a noticeable change, but Subspaces and CLSEP show more differences, particularly in the regional models, see \autoref{fig:heatmap_dense_other} and \autoref{fig:heatmap_region_other}.

\end{document}